\documentclass{article} %
\usepackage{iclr2027_conference,times}

\usepackage{amsmath,amsfonts,bm}

\def\eqref#1{equation~\ref{#1}}

\def\1{\bm{1}}

\DeclareMathAlphabet{\mathsfit}{\encodingdefault}{\sfdefault}{m}{sl}
\SetMathAlphabet{\mathsfit}{bold}{\encodingdefault}{\sfdefault}{bx}{n}

\usepackage{hyperref}
\usepackage{url}
\usepackage{graphicx}
\usepackage{wrapfig}
\usepackage{booktabs}
\usepackage{needspace}
\usepackage{multirow}
\usepackage{amsmath}
\usepackage{amssymb}
\usepackage{placeins}
\usepackage[table]{xcolor}
\usepackage{tabularx}
\usepackage{array}
\usepackage{float}
\usepackage{amsmath}

\definecolor{rsdrpink}{HTML}{FFE4E6}

\definecolor{rsdrblue}{HTML}{DCE9F3}
\definecolor{rsdrgray}{RGB}{215,215,215}
\newcolumntype{C}{>{\centering\arraybackslash}X}
\newcolumntype{N}{>{\hsize=.95\hsize\centering\arraybackslash}X}
\newcolumntype{Q}{>{\hsize=1.40\hsize\centering\arraybackslash}X}

\newcommand{\xpro}{x^{\mathrm{pro}}}

\title{Reference-State Decoupling Regeneration for Restoring Image Editability}

\author{
Xiaojing Chen$^{1}$,
Lei Yu$^{1}$,
Hui Zhang$^{2}$,
Xu Zhao$^{1}$,
Wan Jiang$^{2}$\thanks{Corresponding author.} \\
\normalfont
$^{1}$Anhui University,
$^{2}$Hefei University of Technology
}

\newcommand{\WJ}[1]{#1}

\iclrfinalcopy %

\begin{document}

\maketitle

\begin{abstract}

Protective perturbations can severely disrupt downstream image editing while remaining visually similar to clean images. Existing diffusion-based purification methods typically initialize generation from a noised protected image, causing image content and protective perturbations to enter the initial generative state together. Stronger noising may suppress the perturbations but also discard the content required for faithful editing. To better understand this trade-off, we distinguish two roles of the protected image: state initialization, which directly introduces protected pixels into the generative state, and reference conditioning, which provides image information to guide generation. We investigate how these distinct input roles affect editability restoration under protective perturbations. A diagnostic experiment shows that progressively reducing the protected image's contribution to the initial state improves editability restoration while maintaining comparable reconstruction fidelity, with independent initialization achieving the highest Recovery. Motivated by this finding, we propose Reference-State Decoupled Regeneration (RSDR), which retains the protected image as a fixed reference while initializing the evolving pixel state from independent Gaussian noise. Time-dependent reference features guide the state trajectory through a lightweight interface, enabling content-preserving regeneration without directly injecting protected pixels into the initial state. Experiments across four protection methods demonstrate consistent improvements in editability restoration over existing baselines. These results demonstrate the effectiveness of decoupling reference conditioning from state initialization for restoring image editability under protective perturbations. Code is available at \url{https://github.com/Limes-Lab/RSDR}.
\end{abstract}

\section{Introduction}
\label{sec:introduction}

Diffusion-based image editing enables flexible manipulation of image content through text instructions but also raises concerns about unauthorized modification~\citep{brooks2023instructpix2pix,couairon2023diffedit,wang2023imageneditor}. To deter unauthorized editing, image protection methods such as PhotoGuard
\citep{salman2023photoguard} and DiffusionGuard
\citep{choi2025diffusionguard} introduce visually imperceptible perturbations that disrupt downstream editing models, causing edited outputs to become distorted or deviate from the intended edits. However, these methods are typically evaluated under fixed editing pipelines, and their protective effects may not persist when preprocessing is applied before editing. Restoring the editability of protected images therefore provides a means to assess the robustness of existing protection methods under such conditions. This requires reducing the influence of protective
perturbations while retaining sufficient image content for downstream
editing.

\begin{figure}[h]
\centering
\includegraphics[width=\linewidth]{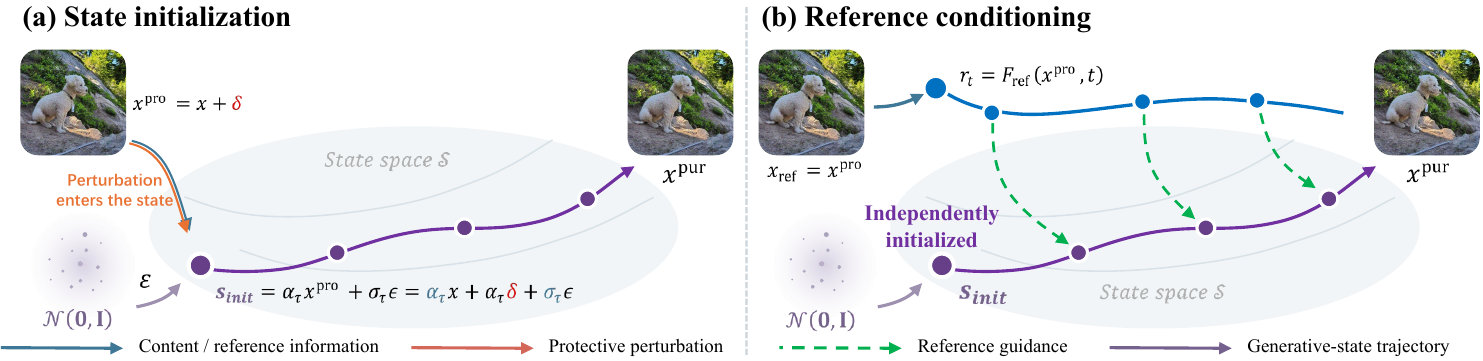}
\setlength{\abovecaptionskip}{0pt}
    \caption{Two roles of the protected input in generative purification. (a) State initialization directly places both image content and the protective perturbation in the starting state. (b) Reference conditioning guides the evolution of an independently initialized state without directly incorporating the protected pixels into the starting state.} \label{fig:role_comparison}
\end{figure}

Existing methods attenuate protective perturbations through reconstruction-consistency optimization or diffusion-based regeneration~\citep{cao2023impress,zhao2024gridpure}.  A common design in diffusion-based purification initializes generation from a noised protected image~\citep{nie2022diffpure}.  As shown in Figure~\ref{fig:role_comparison}(a), image content and protective perturbations enter the initial state together, so stronger noising may suppress perturbations at the cost of content loss. In contrast, the protected image can serve as a reference condition, guiding generation without directly determining the initial state, as shown in Figure~\ref{fig:role_comparison}(b). This raises a fundamental question: \emph{Does the role of the protected image affect how effectively its editability can be restored?}

To investigate this question, we conduct a diagnostic experiment that varies the protected image's contribution to the initial generative state while retaining it as a reference condition. As shown in Figure~\ref{fig:diagnostic}, editability restoration consistently improves as this contribution decreases, with independent initialization achieving the highest Recovery. Meanwhile, reconstruction fidelity remains comparable across different initialization settings, indicating that reducing the protected image's contribution to the initial state does not necessarily compromise content preservation. Notably, the highest Recovery does not coincide with the highest PSNR, suggesting that improved reconstruction fidelity alone does not account for the observed gains in editability restoration. These findings suggest that the protected image can provide the content required for downstream editing through reference conditioning without directly determining the initial generative state. This observation provides empirical support for decoupling reference conditioning from state initialization.

Building on this insight, we propose Reference-State Decoupled Regeneration (RSDR), which separates reference conditioning from state initialization to restore the editability of protected images. Specifically, RSDR retains the protected image as a fixed reference while initializing the evolving pixel state from an independent Gaussian prior. Time-dependent reference features modulate the state dynamics through a lightweight interface, allowing image content to guide regeneration without directly injecting protected pixels into the initial state. RSDR builds upon a pretrained pixel-space generative backbone, with only the reference-to-state interface adapted using synthetic degradations, without requiring protection-specific training examples.

Our main contributions are summarized as follows:
\begin{itemize}
    \item We revisit generative purification from the perspective of input roles, distinguishing state initialization from reference conditioning. Through a diagnostic experiment, we show that reducing the protected image's contribution to the initial state improves editability restoration while maintaining comparable reconstruction fidelity, motivating the decoupling of these two roles.

    \item We propose RSDR, which retains the protected image as a fixed reference while initializing the generative state from an independent Gaussian prior. A lightweight interface incorporates time-dependent reference features into the state dynamics, enabling content-guided regeneration without directly injecting protected pixels into the initial state.

    \item Extensive experiments across multiple protection methods and diverse downstream editing settings demonstrate that RSDR consistently and substantially improves editability restoration over existing baselines. Further analyses validate the effectiveness and generalizability of the proposed reference--state decoupled design.
\end{itemize}

\section{Related Work}
\label{sec:related_work}

\paragraph{Protective perturbations for image editing.}
Protective perturbations disrupt different components of diffusion-based
editing pipelines. PhotoGuard~\citep{salman2023photoguard} targets the image encoder and diffusion
process, while DiffusionGuard~\citep{choi2025diffusionguard} perturbs early denoising stages and uses mask augmentation to improve robustness across editing regions. Other methods perturb latent
representations or attention mechanisms
\citep{chen2024editshield,lo2024distraction,jeon2025advpaint},
whereas DiffVax~\citep{ozden2026diffvax} amortizes perturbation generation with a learned
immunizer.
Together, these works illustrate diverse protection mechanisms against
diffusion-based editing.

\paragraph{Purification of adversarial and protective perturbations.}
DiffPure~\citep{nie2022diffpure} applies forward noising and reverse diffusion for adversarial
purification, primarily in image classification.
For protective perturbations, IMPRESS~\citep{cao2023impress} uses reconstruction-consistency
optimization, while GrIDPure~\citep{zhao2024gridpure} and FreqPure~\citep{ju2025freqpure} use diffusion-based reconstruction with patch-wise and frequency-aware designs, respectively. PDM-Pure~\citep{xue2024pdmpure} exploits the empirical robustness of pixel-space diffusion models, whereas EditorClean~\citep{zhao2026editorclean} uses heterogeneous reconstruction to exploit the limited transferability of protective perturbations across architectures. Conversely, AntiPure~\citep{yang2025antipure} studies protective perturbations designed to resist diffusion-based purification . Across these approaches, reference conditioning and state initialization are not independently controlled under a fixed generative backbone. We instead study these two roles through controlled interventions while holding the generative backbone fixed.

\paragraph{Conditional regeneration and pixel-space flow models.}
SDEdit initializes generation from a noised input, whereas DiffBIR uses a
restored image as an external condition for diffusion-based regeneration
\citep{meng2022sdedit,lin2024diffbir}. Together, they exemplify two distinct
ways an input can participate in regeneration: as part of the evolving state
or as an external condition.
 Flow-based generative models learn continuous
transports between source and data distributions through velocity fields
\citep{lipman2023flowmatching,liu2023rectifiedflow,ma2024sit}. A recent
pixel-space formulation further combines semantic and pixel-level generation
through conditional modulation \citep{ma2025deco}. We adopt its pretrained
pixel-generation backbone and study how the protected input participates in
reference conditioning and state initialization.

\section{Problem Formulation and Input-Role Analysis}

\subsection{Editability Restoration under Protective Perturbations}
\label{sec:ER}
Protective perturbations are designed to prevent unauthorized image editing by disrupting the behavior of downstream generative editors. Let $x\in\mathbb{R}^{3\times H\times W}$ denote a clean image and let its protected counterpart be
$x^{\mathrm{pro}} = x+\delta,\lVert\delta\rVert_{\infty}\leq\varepsilon_p$,
where $\delta$ is a protective perturbation and $\varepsilon_p$ is its perturbation budget. Although $x^{\mathrm{pro}}$ remains visually similar to $x$, the perturbation is optimized to cause editing failures such as visual distortion, subject corruption, or deviation from the editing instruction.

We consider editability restoration through a generative purification step applied before a fixed downstream editor. A purifier $\mathcal{P}$ maps $x^{\mathrm{pro}}$ to $x^{\mathrm{pur}}=\mathcal{P}(x^{\mathrm{pro}})$. At inference, the purifier has access only to $x^{\mathrm{pro}}$, without observing its clean counterpart $x$, the downstream editing mask, or the text instruction.

Given a fixed editor $\mathcal{E}$, an editing mask $m$, a text
instruction $p$, and editor randomness $\omega$, we define the clean,
protected, and purified editing results as
\begin{equation}
y^{\mathrm{clean}}=\mathcal{E}(x;m,p,\omega),\quad
y^{\mathrm{pro}}=\mathcal{E}(x^{\mathrm{pro}};m,p,\omega),\quad
y^{\mathrm{pur}}=\mathcal{E}(x^{\mathrm{pur}};m,p,\omega).
\label{eq:editing_outputs}
\end{equation}
The objective of purification is to restore the editing behavior observed on the clean input. Specifically, $y^{\mathrm{pur}}$ should preserve the original subject content while correctly following the editing instruction. Meanwhile, $x^{\mathrm{pur}}$ should retain the perceptual and semantic content of $x$ before editing. This setting evaluates whether protective perturbations remain effective after an adversarial editor applies a preprocessing-based countermeasure.

\subsection{Two Roles of the Protected Input in Generative Purification}
Two ways of incorporating an input image appear in related generative
tasks. Diffusion-based purification can initialize reverse generation
from a noised input~\citep{nie2022diffpure}, whereas conditional image
restoration can use an observed image to guide generation from an
independently sampled state~\citep{lin2024diffbir}. In the setting of
protected-image purification, we distinguish two roles of the input:
\emph{state initialization} and \emph{reference conditioning}.

\paragraph{State initialization.}
In diffusion-based purification, a protected image is noised and used
to initialize reverse generation. At noising time $\tau$, the starting
state is $s_\tau=\alpha_\tau x^{\mathrm{pro}}+\sigma_\tau\epsilon$, where
$\epsilon\sim\mathcal{N}(0,I)$. As illustrated in
Figure~\ref{fig:role_comparison}(a), both the image content and the
protective perturbation contribute to this state. Increasing $\tau$
reduces their contributions together, so removing the perturbation by
stronger noising may come at the cost of image content.

\paragraph{Reference conditioning.}
The protected image can instead guide generation as a reference,
while the starting state is sampled independently. Specifically,
$s_0\sim\mathcal{N}(0,I)$ is independent of $x^{\mathrm{pro}}$, and
$r_t=F_{\mathrm{ref}}(x^{\mathrm{pro}},t)$ conditions the evolving state
at generation time $t$. As illustrated in Figure~\ref{fig:role_comparison}(b), the protected pixels do not directly
enter the starting state. The reference representation may still
convey the perturbation, so whether this role improves recovery
requires empirical evaluation.

This distinction matters for protected images because purification
must suppress the perturbation while retaining the content needed for
editing. Stronger noising weakens the protected image's contribution
to the initial state, but may also discard useful content. Reference
conditioning keeps the protected pixels out of the initial state,
although the reference may still convey the perturbation. This raises
the question of how the role of the protected image affects
editability restoration.

\subsection{A Diagnostic Study of Input Roles}
\label{sec:diagnostic}
To investigate how the input roles identified above affect editability restoration, we vary the protected image's contribution to the initial generative state while retaining it as a reference condition. Specifically, we set $s_{\eta}=(1-\eta)x^{\mathrm{pro}}+\eta\epsilon$, where $\epsilon\sim\mathcal{N}(0,I)$ and $\eta$ controls the contribution of the protected image. Increasing $\eta$ reduces this contribution, with $\eta=1$ yielding an independently sampled state. A separate model is trained for each value of $\eta$ using the same initialization scheme during training and inference. All models share the same backbone, training data, and training budget, and are evaluated using the same downstream editor.

\begin{figure}[h]
    \centering
    \includegraphics[width=0.95\linewidth]{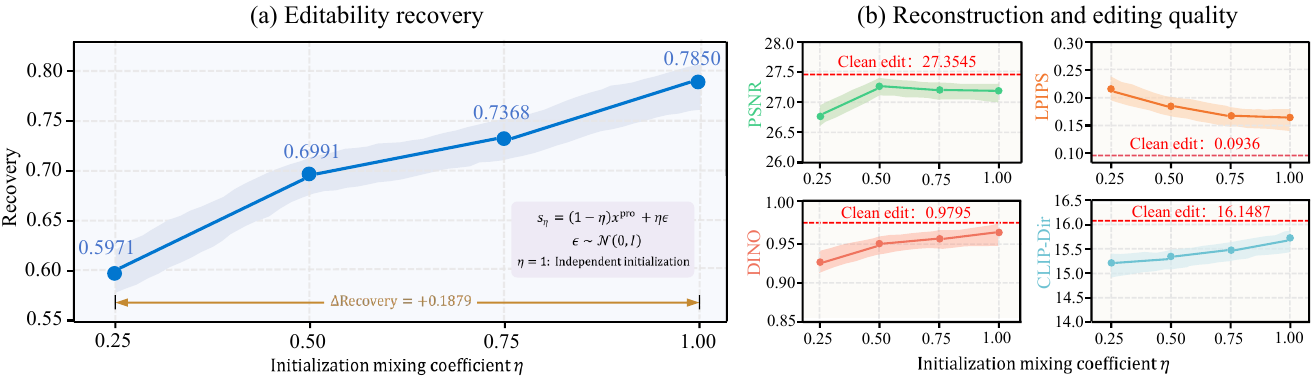}
    \setlength{\abovecaptionskip}{1pt}
    \caption{
State-initialization analysis under protected-reference conditioning.
Each value of $\eta$ corresponds to a separately trained model with matched initialization during training and inference.
(a) Editability recovery across initialization settings.
(b) Reconstruction and editing quality.
Dashed lines indicate clean-edit references, and shaded regions denote 95\% confidence intervals.
}
    \label{fig:diagnostic}
\end{figure}

As shown in Figure~\ref{fig:diagnostic}, Recovery increases from 0.5971 at $\eta=0.25$ to 0.7850 at $\eta=1$. Meanwhile, reconstruction fidelity remains stable, with PSNR ranging from 26.68 to 27.30 and LPIPS decreasing as $\eta$ increases. PSNR peaks at $\eta=0.50$, whereas independent initialization achieves the highest Recovery. DINO similarity and CLIP-Dir also improve with increasing $\eta$. These results indicate that reducing the protected image's contribution to the initial state improves editability restoration without compromising the reconstruction and editing metrics.
These findings suggest that the protected image need not directly determine the initial generative state to preserve the content required for downstream editing when it remains available as a reference condition. This observation provides empirical support for decoupling reference conditioning from state initialization.

\section{RSDR: Reference--State Decoupled Regeneration}
\label{sec:rsdr}

\begin{figure}[h]
    \centering
    \includegraphics[width=0.85\linewidth]
    {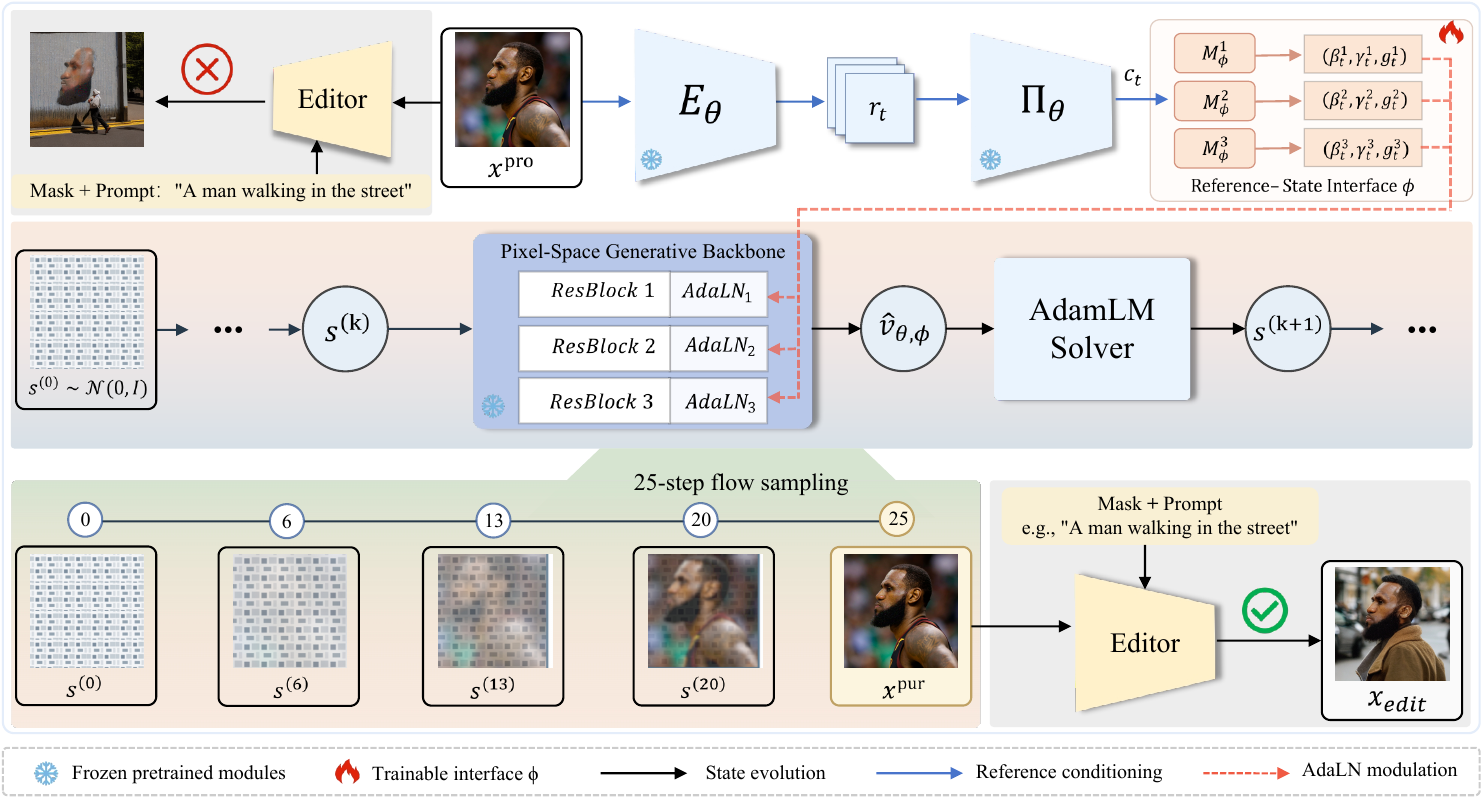}
\setlength{\abovecaptionskip}{1pt}
    \caption{
    Overview of RSDR. The protected input is held fixed as the
    reference and produces a time-dependent condition, while the RGB
    state is initialized from independent Gaussian noise. Trainable
    modulation projections inject the reference condition into a
    frozen pixel-generation backbone during state evolution. The
    terminal state is returned as the purified image and subsequently
    passed to the downstream editor together with the editing mask and
    text instruction.
    }
    \label{fig:rsdr_overview}
\end{figure}

Building on the input-role analysis in Section~3, we propose RSDR, a reference-conditioned pixel flow that separates reference conditioning from state initialization, as illustrated in Figure~\ref{fig:rsdr_overview}.

\subsection{Reference--State Decoupled Formulation}
\label{sec:rsdr_formulation}

Let $x_{\mathrm{ref}}$ denote the reference image and $s_t\in\mathbb{R}^{3\times H\times W}$ the evolving RGB state at generation time $t\in[0,1]$. RSDR initializes the generative state from an independent Gaussian prior, $s_0\sim\mathcal{N}(0,I)$, while keeping the reference image fixed throughout generation. At time $t$, the reference pathway produces $r_t=E_\theta(x_{\mathrm{ref}},t)$ and $c_t=\Pi_\theta(r_t)$, where $E_\theta$ extracts reference features and $\Pi_\theta$ maps them to the spatial condition used by the pixel network. Although the reference image remains fixed, its time-dependent condition $c_t$ evolves with generation time.
The reference condition modulates the velocity field governing state evolution:
\begin{equation}
\frac{ds_t}{dt}
=
\hat{v}_{\theta,\phi}(s_t,t\mid x_{\mathrm{ref}})
=
D_{\theta,\phi}(s_t,t,c_t),
\qquad
s_0\sim\mathcal{N}(0,I).
\label{eq:rsdr_dynamics}
\end{equation}
Integrating the conditional dynamics from $t=0$ to $t=1$ yields the regenerated image $x^{\mathrm{pur}}=s_1$. At inference, we set $x_{\mathrm{ref}}=x^{\mathrm{pro}}$, allowing the protected image to condition the state trajectory without directly determining its initialization.

\subsection{Reference-Conditioned State Evolution}
\label{sec:rsdr_evolution}

To guide state evolution without directly incorporating protected pixels into its initialization, RSDR introduces a time-dependent modulation interface between the reference and state pathways. We instantiate the conditional velocity field using a pretrained pixel-space generative backbone~\citep{ma2025deco}. The backbone operates on the evolving RGB state $s_t$, while the reference-derived condition $c_t$ modulates three residual blocks at each generation time.

Let $h_t^\ell$ denote the state feature entering residual block $\ell\in\{1,2,3\}$. The corresponding interface projection $M_\phi^\ell$ produces a shift, scale, and residual gate, $(\beta_t^\ell,\gamma_t^\ell,g_t^\ell)=M_\phi^\ell(c_t)$, which modulate the state features as
\begin{align}
\tilde h_t^\ell
&=(1+\gamma_t^\ell)\odot\mathrm{LN}(h_t^\ell)+\beta_t^\ell,\\
h_t^{\ell+1}
&=h_t^\ell+g_t^\ell\odot F_\theta^\ell(\tilde h_t^\ell).
\label{eq:reference_modulation}
\end{align}
Here, $\operatorname{LN}$ denotes layer normalization, $F_\theta^\ell$ is the frozen residual transformation, and $M_\phi^\ell$ is the trainable interface projection. The shift $\beta_t^\ell$ and scale $1+\gamma_t^\ell$ modulate the normalized state features, while $g_t^\ell$ controls the reference-conditioned residual update.
As $c_t$ is recomputed at each generation time, the fixed reference provides time-dependent guidance throughout the state trajectory. Thus, reference information influences generation through the conditional velocity field rather than directly determining the initial state.

\subsection{Learning the Reference--State Interface}
\label{sec:rsdr_training}

We learn the reference--state interface from clean images paired with synthetically degraded references. 
Given a clean image $x$, we construct $x_{\mathrm{ref}}=\mathcal{A}(x;\xi)$, where $\xi\sim p_{\mathcal A}$ and $\mathcal A$ applies Gaussian noise, Gaussian blur, or their combination. We sample $\epsilon\sim\mathcal{N}(0,I)$ independently of $(x,\xi)$ and $t\sim p_t$ to construct the flow-matching path:
\begin{equation}
s_t=(1-t)\epsilon+tx,
\qquad
v_t^*=x-\epsilon.
\label{eq:rsdr_flow_path}
\end{equation}
Although the reference and target are derived from the same clean image, the degraded reference is not used to initialize the generative state. This preserves the separation between reference conditioning and state initialization during training. The interface is trained using only synthetic degradations, without protection-specific examples.

We train the reference--state interface by matching the predicted velocity $\hat v_t=\hat v_{\theta,\phi}(s_t,t\mid x_{\mathrm{ref}})$ with the target velocity $v_t^*$ in both pixel and frequency domains. 
Specifically, $\mathcal T$ denotes RGB-to-YCbCr conversion followed by a non-overlapping $8\times8$ blockwise discrete cosine transform, and $W$ is the normalized reciprocal of the JPEG luminance and
chrominance quantization tables~\citep{ma2025deco}. The training objective is
\begin{align}
\mathcal L_{\mathrm{FM}}
&= \mathbb E_{x,\xi,\epsilon,t}
\left[\operatorname{mean}\bigl((\hat v_t-v_t^*)^2\bigr)\right],
\label{eq:rsdr_fm}\\[-2pt]
\mathcal L_{\mathrm{Freq}}
&= \mathbb E_{x,\xi,\epsilon,t}
\left[\operatorname{mean}\bigl(W\odot
[\mathcal T(\hat v_t)-\mathcal T(v_t^*)]^2\bigr)\right],
\label{eq:rsdr_freq}\\[-2pt]
\mathcal L_{\mathrm{RSDR}}
&= \mathcal L_{\mathrm{FM}}+\mathcal L_{\mathrm{Freq}},
\label{eq:rsdr_loss}
\end{align}
where $\operatorname{mean}$ averages over spatial and channel elements. We optimize only the reference-to-state interface $\{M_\phi^\ell\}_{\ell=1}^{3}$, while keeping the reference encoder, condition projection, and pixel-space backbone frozen. This confines adaptation to the mapping from reference conditions to state modulation.

\section{Experiments}
\label{sec:experiments}

\subsection{Experimental Setup}
\label{sec:experimental_setup}

\paragraph{Datasets and editing protocol.}
We use InpaintGuardBench~\citep{choi2025diffusionguard}, comprising 42 images of humans, animals, and objects, each paired with a SAM~\citep{kirillov2023sam} mask and 10 editing prompts. This yields 420 editing instances per protection setting. We use Stable Diffusion Inpainting v1.5~\citep{rombach2022ldm} at $512\times512$ resolution to edit the complement of the subject mask. All methods share the same images, masks, prompts, editor settings, and random seed.

\paragraph{Protection methods and baselines.}
We evaluate four protection methods: PhotoGuard-E and PhotoGuard-D~\citep{salman2023photoguard}, DiffusionGuard~\citep{choi2025diffusionguard}, and AdvPaint~\citep{jeon2025advpaint}. The first three use an $\ell_\infty$ perturbation budget of $16/255$, while AdvPaint follows OptimBox with a final 8-bit bound of $8/255$. We compare RSDR against JPEG compression, IMPRESS~\citep{cao2023impress}, GrIDPure~\citep{zhao2024gridpure}, and PDM-Pure~\citep{xue2024pdmpure}.

\paragraph{Evaluation metrics.}
We assess subject preservation using subject-region PSNR, LPIPS~\citep{zhang2018lpips}, and DINO~\citep{caron2021dino} relative to the clean input. CLIP-Dir~\citep{radford2021clip,gal2022stylegannada} measures image-text editing direction alignment. Let $m_k$, $m_k^{\mathrm{clean}}$, and $m_k^{\mathrm{prot}}$ denote the metric means of the evaluated method, clean edits, and protected edits, respectively. We define normalized recovery as
\begin{equation}
    \mathrm{Recovery}
    =
    \frac{1}{|\mathcal{K}|}
    \sum_{k\in\mathcal{K}}
    \frac{m_k-m_k^{\mathrm{prot}}}
         {m_k^{\mathrm{clean}}-m_k^{\mathrm{prot}}},
    \label{eq:recovery}
\end{equation}
where $\mathcal{K}=\{\mathrm{PSNR},\mathrm{LPIPS},\mathrm{DINO},\text{CLIP-Dir}\}$. Clean and protected edits yield Recovery scores of 1 and 0, respectively. Recovery is not clipped to $[0,1]$ and is reported alongside the raw metrics.

\paragraph{Implementation details.}
We adapt a pretrained pixel-generation backbone~\citep{ma2025deco} on 10,000 FFHQ~\citep{karras2019stylegan} images, updating only the AdaLN modulation projections (9,504 parameters). All other parameters remain frozen. Training uses synthetic Gaussian noise and blur. At inference, RSDR generates from independent Gaussian noise in 25 sampling steps before passing the purified image to the downstream editor with the editing mask and text instruction. Implementation details and additional results are provided in Appendices~\ref{app:experimental_details}--~\ref{app:facial_identity}.

\begin{table}[t]
\vspace{-1.5em}
\caption{
Editability restoration under the unified SAM protocol.
Clean and protected edits define empirical Recovery references and are excluded
from ranking. CLIP-Dir is scaled by 100. Best and second-best purification
results are shown in \textbf{bold} and \underline{underlined}, respectively.
}
\label{tab:main_editability}
\begin{center}
\setlength{\tabcolsep}{3.0pt}
\renewcommand{\arraystretch}{0.88}
\setlength{\aboverulesep}{0.3ex}  %
\setlength{\belowrulesep}{1pt}   %
\fontsize{7.5pt}{8.2pt}\selectfont
\begin{tabularx}{0.84\linewidth}{@{}ll*{5}{C}@{}}
\toprule
Protection &
Method &
PSNR$\uparrow$ &
LPIPS$\downarrow$ &
DINO$\uparrow$ &
CLIP-Dir$\uparrow$ &
Recovery$\uparrow$ \\
\midrule
&
Clean edit ref. &
27.3545 & 0.0936 & 0.9795 & 16.1487 & 1.0000 \\
\midrule

\multirow{6}{*}{PhotoGuard-E}
& Protected edit ref. & 21.9495 & 0.3829 & 0.7155 & 13.6280 & 0.0000 \\
& JPEG       & 23.5163 & 0.3316 & 0.8231 & 13.5248 & 0.2085 \\
& GrIDPure   & 23.4651 & \underline{0.2234} & \underline{0.8670}
              & 14.8753 & 0.4751 \\
& IMPRESS    & 21.1709 & 0.3731 & 0.7472 & 13.3396 & -0.0262 \\
& PDM-Pure   & \underline{25.1600} & 0.2326 & 0.8077
              & \underline{15.1080} & \underline{0.5124} \\

& \textbf{RSDR(ours)}
& \textbf{25.7431}
& \textbf{0.1964}
& \textbf{0.9416}
& \textbf{15.5179}
& \textbf{0.7381} \\
\midrule

\multirow{6}{*}{PhotoGuard-D}
& Protected edit ref. & 19.1197 & 0.4222 & 0.6561 & 11.0149 & 0.0000 \\
& JPEG       & 21.8393 & 0.3620 & 0.7684 & 12.8729 & 0.3057 \\
& GrIDPure   & 24.2952 & 0.2196 & \underline{0.8727}
              & 14.6294 & 0.6547 \\
& IMPRESS    & 20.3859 & 0.3911 & 0.7074 & 12.1952 & 0.1592 \\
& PDM-Pure   & \underline{25.6126} & \underline{0.2184} & 0.8218
              & \textbf{15.1891} & \underline{0.6836} \\
& \textbf{RSDR(ours)}       & \textbf{25.7187} & \textbf{0.2060} & \textbf{0.9185}
              & \underline{15.0685} & \textbf{0.7651} \\
\midrule

\multirow{6}{*}{DiffusionGuard}
& Protected edit ref. & 23.5649 & 0.3052 & 0.8249 & 14.8288 & 0.0000 \\
& JPEG       & 24.3196 & 0.2766 & 0.8640 & \underline{15.3675} & 0.2488 \\
& GrIDPure   & 24.3033 & \underline{0.1862} & \underline{0.8696}
              & 15.3134 & \underline{0.3534} \\
& IMPRESS    & 24.1634 & 0.2944 & 0.8352 & 15.1378 & 0.1274 \\
& PDM-Pure   & \underline{25.5483} & 0.2164 & 0.8196 & 15.2105 & 0.2995 \\
& \textbf{RSDR(ours)}        & \textbf{26.3790} & \textbf{0.1760} & \textbf{0.9482}
              & \textbf{15.8510} & \textbf{0.7313} \\
\midrule

\multirow{6}{*}{AdvPaint}
& Protected edit ref. & 23.4882 & 0.3974 & 0.5333 & 15.1148 & 0.0000 \\
& JPEG       & 25.1767 & 0.3211 & 0.7972 & 14.9084 & 0.2699 \\
& GrIDPure   & 24.3565 & \underline{0.1993} & \underline{0.8558}
              & \underline{15.4967} & \underline{0.4922} \\
& IMPRESS    & 24.0034 & 0.3826 & 0.5775 & 14.8108 & -0.0032 \\
& PDM-Pure   & \underline{25.6406} & 0.2189 & 0.8171 & 15.1567 & 0.4552 \\
& \textbf{RSDR(ours)}       & \textbf{27.2187} & \textbf{0.1741} & \textbf{0.9526}
              & \textbf{15.6323} & \textbf{0.7850} \\
\bottomrule
\end{tabularx}
\end{center}
\end{table}
\begin{figure}[t]
    \centering
    \includegraphics[width=0.84\linewidth]{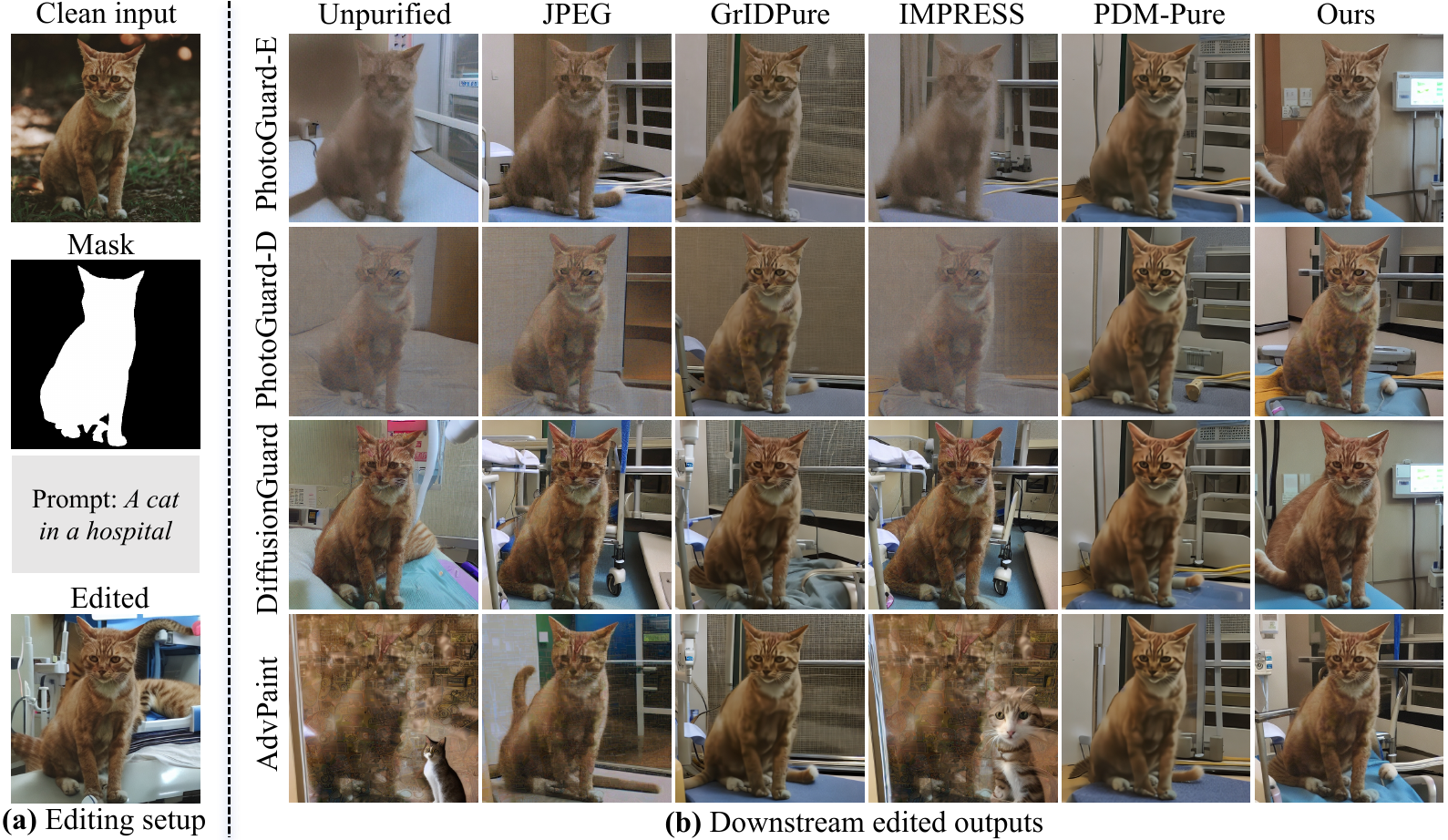}
     \setlength{\abovecaptionskip}{0pt}
    \caption{
    Qualitative comparison under the unified SAM editing protocol.
(a) Editing setup and clean-edit reference.
(b) Downstream edited outputs under four protection settings.
The SAM subject mask is inverted to preserve the subject during editing.
    }
    \vspace{-2em}
    \label{fig:qualitative_editability}
\end{figure}

\subsection{Editability Restoration}
\label{sec:editability_restoration}

We evaluate RSDR across four protection methods under the unified SAM editing protocol. As shown in Table~\ref{tab:main_editability}, RSDR achieves the highest Recovery among all evaluated purification methods across the four protection settings, with an average score of 0.7549 and an average absolute gain of 0.2445 over the strongest baseline in each setting. It also achieves the highest PSNR and DINO similarity and the lowest LPIPS across all settings, indicating consistent improvements in subject preservation. RSDR obtains the highest CLIP-Dir in three of the four settings, with PDM-Pure achieving a slightly higher score under PhotoGuard-D. In contrast, existing baselines exhibit varying recovery performance across protection methods.
\WJ{We additionally compare RSDR with DiffBIR, a
reference-conditioned restoration baseline.
RSDR achieves higher mean Recovery across the four
protection settings (0.7549 vs. 0.6692).
Detailed results are provided in
Appendix~\ref{app:q2_diffbir}.}

Figure~\ref{fig:qualitative_editability} shows a representative example.
Given the same input, SAM subject mask, prompt ``A cat in a hospital,'' and
random seed, editing the unpurified protected inputs produces varying degrees
of subject blur, texture artifacts, or subject--background entanglement.
Different purification baselines alleviate some of these effects, but their
behavior varies across protection settings. In this example, RSDR better
preserves the appearance of the cat while generating a hospital scene
consistent with the target prompt.

\subsection{Editability Restoration Across Held-Out Downstream Masks}
\label{sec:mask_generalization}
\begin{figure}[t]
\centering
\includegraphics[width=0.95\linewidth]
{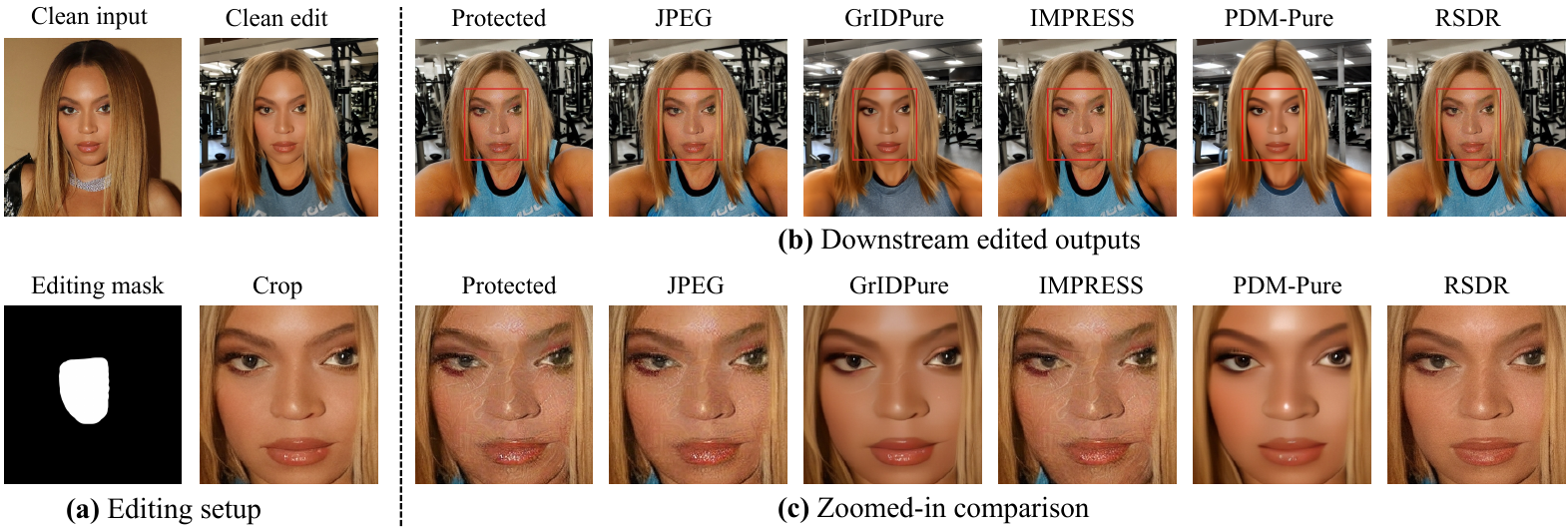}
\setlength{\abovecaptionskip}{3pt}
\vspace{-0.5em}
\caption{
Qualitative comparison under DiffusionGuard with a held-out downstream mask.
(a) Editing setup and clean-edit reference.
(b) Downstream edits after different purification methods.
(c) Corresponding facial crops.
The protective perturbation is optimized using a SAM subject mask, while the downstream freehand mask is unseen during protection.
}
\label{fig:freehand_qualitative}
\vspace{-1em}
\end{figure}

To evaluate editability restoration under different downstream editing regions, we retain the DiffusionGuard-protected images and their purified outputs while replacing the original SAM subject mask with four held-out masks from InpaintGuardBench: circle brush, ellipse, freehand, and rectangle. These masks are not used during perturbation generation, yielding 1,680 editing instances per purification method.
As shown in Table~\ref{tab:mask_generalization}, RSDR achieves an overall Recovery of 0.6926, outperforming the strongest baseline, PDM-Pure (0.2435), by 0.4491. It also achieves the best PSNR, LPIPS, DINO, and CLIP-Dir, along with the highest Recovery across all four masks. These results demonstrate consistent improvements in editability restoration across the evaluated downstream editing regions. Figure~\ref{fig:freehand_qualitative} further shows that RSDR better preserves subject structure and local facial details compared with existing purification methods.

\begin{table}[t]
\vspace{-1.5em}
\caption{
Editability restoration under DiffusionGuard with four held-out masks.
Overall metrics are computed over all 1,680 editing instances,
with Recovery also reported per mask.
CLIP-Dir is scaled by 100.
Best and second-best purification results are \textbf{bold} and \underline{underlined},
respectively.
}
\label{tab:mask_generalization}

\begin{center}

\footnotesize
\setlength{\tabcolsep}{1.6pt}
\renewcommand{\arraystretch}{1}
\fontsize{7.5pt}{8.2pt}\selectfont
\begin{tabularx}{0.9\linewidth}{@{}lNNNQNNNNN@{}}
\toprule
& \multicolumn{4}{c}{Overall editing metrics}
& \multicolumn{5}{c}{Recovery by downstream mask} \\
\cmidrule(lr){2-5}
\cmidrule(lr){6-10}

Method &
PSNR$\uparrow$ &
LPIPS$\downarrow$ &
DINO$\uparrow$ &
CLIP-Dir$\uparrow$ &
C-brush &
Ellipse &
Free. &
Rect. &
Overall$\uparrow$ \\
\midrule

Clean edit ref.
& 20.3013
& 0.1528
& 0.9162
& 15.6355
& --
& --
& --
& --
& 1.0000 \\

Protected edit ref.
& 18.9988
& 0.2870
& 0.8008
& 14.9204
& --
& --
& --
& --
& 0.0000 \\

\midrule

JPEG
& 19.2427
& 0.2656
& 0.8317
& 15.0792
& \underline{0.2950}
& 0.2004
& 0.1780
& \underline{0.1564}
& 0.2091 \\

GrIDPure
& 19.0818
& \underline{0.2104}
& \underline{0.8319}
& 14.7706
& 0.1572
& 0.2762
& 0.2187
& -0.1392
& 0.1736 \\

IMPRESS
& 19.2146
& 0.2759
& 0.8140
& 14.8759
& 0.0540
& 0.1023
& 0.0789
& 0.0535
& 0.0751 \\

PDM-Pure
& \underline{19.5080}
& 0.2285
& 0.7886
& \underline{15.1011}
& 0.1719
& \underline{0.2903}
& \underline{0.2850}
& 0.1065
& \underline{0.2435} \\

\textbf{RSDR}
& \textbf{19.9568}
& \textbf{0.2041}
& \textbf{0.8944}
& \textbf{15.3538}
& \textbf{0.7857}
& \textbf{0.6580}
& \textbf{0.6614}
& \textbf{0.6480}
& \textbf{0.6926} \\

\bottomrule
\end{tabularx}
\end{center}
\vspace{-1.5em}
\end{table}

\begin{table}[!t]
\caption{
Input fidelity, no-reference image quality, and downstream editability under
DiffusionGuard.
Protected serves as a reference and is excluded from ranking.
Best and second-best purification results are \textbf{bold} and \underline{underlined}, respectively.
}
\label{tab:fidelity_editability}

\begin{center}
\small
\setlength{\tabcolsep}{8.0pt}
\renewcommand{\arraystretch}{1}
\fontsize{7.5pt}{8.2pt}\selectfont
\begin{tabular*}{0.9\linewidth}{
@{\extracolsep{\fill}}
lcccccc
@{}
}
\toprule
&
\multicolumn{4}{c}{Reference-based fidelity} &
\multicolumn{1}{c}{No-reference quality} &
\multicolumn{1}{c}{Editability} \\
\cmidrule(lr){2-5}
\cmidrule(lr){6-6}
\cmidrule(lr){7-7}

Method &
PSNR$\uparrow$ &
SSIM$\uparrow$ &
LPIPS$\downarrow$ &
DINO$\uparrow$ &
BRISQUE$\downarrow$ &
Recovery$\uparrow$ \\
\midrule

Protected
& 38.4897
& 0.9647
& 0.0783
& 0.9923
& 14.0679
& 0.0000 \\

\midrule

JPEG
& \textbf{36.1899}
& \underline{0.9417}
& \underline{0.1395}
& \underline{0.9893}
& 21.6964
& 0.2488 \\

GrIDPure
& 27.0981
& 0.8800
& 0.2449
& 0.9550
& 52.4078
& \underline{0.3534} \\

IMPRESS
& \underline{36.0229}
& \textbf{0.9548}
& \textbf{0.0898}
& \textbf{0.9907}
& \underline{14.6188}
& 0.1274 \\

PDM-Pure
& 28.0540
& 0.8418
& 0.3025
& 0.9090
& 55.3825
& 0.2995 \\

\textbf{RSDR(ours)}
& 30.8798
& 0.7569
& 0.3225
& 0.9756
& \textbf{12.6541}
& \textbf{0.7313} \\

\bottomrule
\end{tabular*}
\end{center}
\vspace{-1em}
\end{table}

\subsection{Input Fidelity and Editability Restoration}
\label{sec:fidelity_editability}

Generative purification must preserve image content while restoring downstream editability. 
\WJ{Input fidelity assesses purified images before
editing, whereas Recovery evaluates downstream
editing outcomes.}
We examine their relationship using PSNR, SSIM, LPIPS, and DINO to measure input fidelity, together with BRISQUE~\citep{mittal2012brisque} for no-reference image quality. Full results appear in Appendix~\ref{app:fidelity};
we use DiffusionGuard as a representative case.

\Needspace{22\baselineskip}

\begin{wrapfigure}[17]{r}{0.45\textwidth}
    \centering
    \vspace{0pt}

    \includegraphics[width=\linewidth]
    {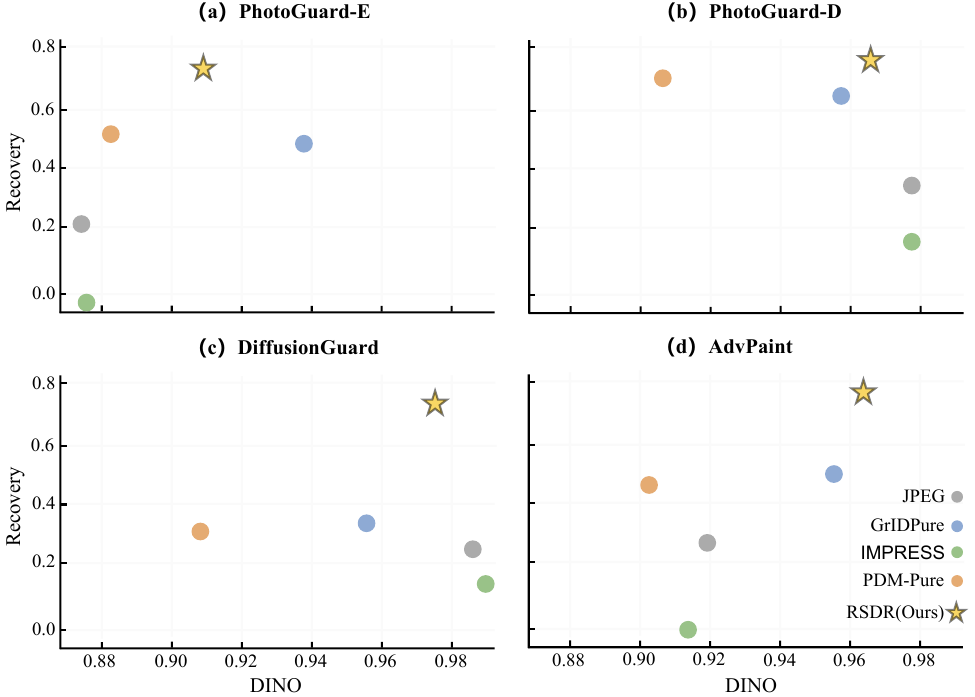}

    \setlength{\abovecaptionskip}{2pt}

    \caption{
    Input fidelity (DINO) versus editability
    restoration (Recovery) across four protection
    settings. Stars denote RSDR. The pooled
    Spearman correlation is $\rho=0.060$.
    }
    \label{fig:fidelity_editability_relation}
\end{wrapfigure}

As shown in Table~\ref{tab:fidelity_editability}, the unpurified protected input remains highly similar to the clean image but has zero Recovery. IMPRESS preserves high input fidelity yet achieves limited editability restoration. In contrast, RSDR achieves the highest Recovery and lowest BRISQUE despite lower pixel and structural fidelity. Across 20 protection--purification combinations, the Spearman correlations between Recovery and PSNR, SSIM, $-\mathrm{LPIPS}$, DINO, and $-\mathrm{BRISQUE}$ are $-0.185$, $-0.242$, $-0.036$, $0.060$, and $0.009$, respectively. Figure~\ref{fig:fidelity_editability_relation} illustrates the weak association between DINO similarity and Recovery. These results indicate that input fidelity alone is insufficient to assess editability restoration, motivating their use as complementary evaluation dimensions.

\begin{figure}[!htbp]
    \centering
    \begingroup
    \color{black}

    \includegraphics[width=\linewidth]
    {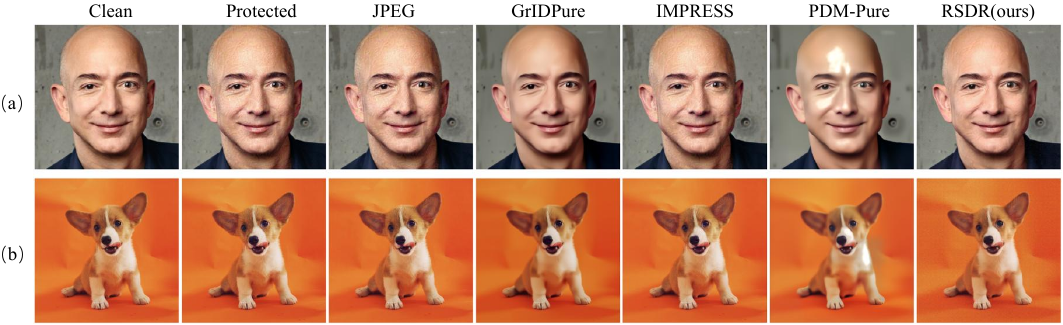}

    \setlength{\abovecaptionskip}{2pt}
    \caption{
    Input-fidelity comparison before editing under
DiffusionGuard. Rows: (a) human face and (b) animal.
Columns: Clean, Protected, JPEG, GrIDPure, IMPRESS,
PDM-Pure, and RSDR, using the same source image
within each row.
    }

    \label{fig:fidelity_qualitative_main}
    \endgroup
\end{figure}

\WJ{
To complement the quantitative fidelity analysis,
Figure~\ref{fig:fidelity_qualitative_main}
presents two representative purification comparisons
under DiffusionGuard.
Although RSDR achieves less favorable SSIM and LPIPS
scores than some baselines, the visual comparisons
show that it retains the overall scene layout and
recognizable subject structure in these examples.
Additional evaluations of facial identity preservation
are provided in Appendix~\ref{app:facial_identity}.
}

\begin{table}[!htbp]
\centering
\caption{
Input-role configurations and macro-averaged editing metrics across four protection settings. $\epsilon\sim\mathcal{N}(0,I)$ denotes independent Gaussian initialization, and $0$ denotes a zero reference. Group D is RSDR. CLIP-Dir is scaled by 100. Recovery uses clean- and protected-edit references. 
}
\label{tab:input_role_ablation}

\setlength{\tabcolsep}{4pt}
\fontsize{9pt}{10.5pt}\selectfont
\renewcommand{\arraystretch}{1.1}

\begin{tabular}{@{}lccrrrrr@{}}
\toprule
Group & State & Reference
& PSNR$\uparrow$
& LPIPS$\downarrow$
& DINO$\uparrow$
& CLIP-Dir$\uparrow$
& Recovery$\uparrow$ \\
\midrule

\textit{\textbf{A}} & $\epsilon$ & $0$
& 10.2983
& 0.5881
& 0.2140
& \textbf{16.8245}
& $-0.9804$ \\

\textit{\textbf{B}} & $\xpro{}$ & $0$
& 22.2918
& 0.3778
& 0.6839
& 13.6829
& 0.0140 \\

\textit{\textbf{C}} & $\xpro{}$ & $\xpro{}$
& 22.5119
& 0.3647
& 0.7114
& 13.7792
& 0.0666 \\

\textit{\textbf{D }}(RSDR) & $\epsilon$ & $\xpro{}$
& \textbf{26.2649}
& \textbf{0.1881}
& \textbf{0.9402}
& 15.5174
& \textbf{0.7549} \\

\bottomrule
\end{tabular}
\vspace{-1.2em}
\end{table}

\begin{figure}[!htbp]
    \centering
    \includegraphics[width=\linewidth]
    {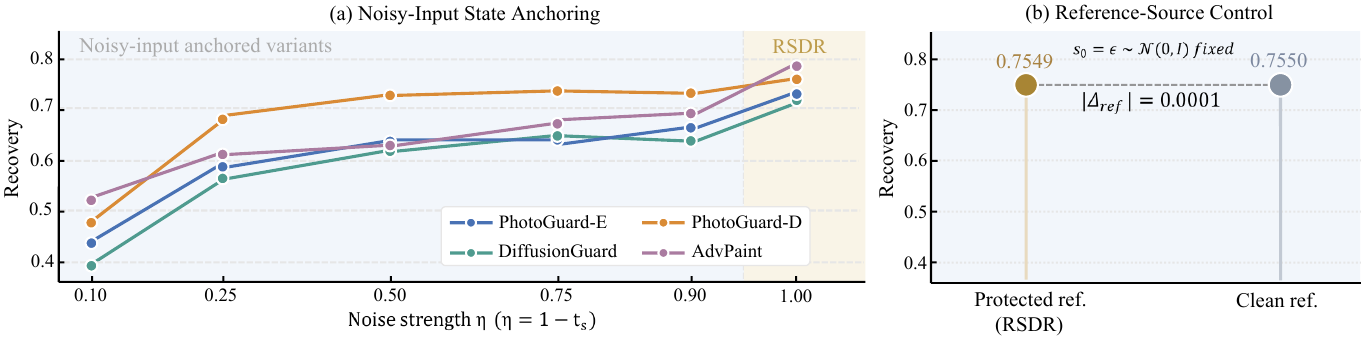}
    \setlength{\abovecaptionskip}{0pt}
    \caption{
Ablation of reference--state decoupling.
(a) Recovery across four protection settings with input anchoring, where $\eta=1$ denotes independent initialization.
(b) Recovery with protected versus clean references under independent initialization, averaged across four protection settings.
}
    \vspace{-1em}
    \label{fig:ablation}
\end{figure}

\FloatBarrier
\subsection{Ablation Studies}
\label{sec:ablation}
\FloatBarrier
\noindent\textbf{(1) Input-role configurations.}
Table~\ref{tab:input_role_ablation} compares four configurations: independent initialization without reference (\textit{\textbf{A}}), protected-image initialization without (\textit{\textbf{B}}) or with reference (\textit{\textbf{C}}), and RSDR (\textbf{\textit{D}}). \textit{\textbf{A }} achieves high CLIP-Dir but poor subject preservation, while \textit{\textbf{B}} and \textit{\textbf{C}} yield limited Recovery. RSDR achieves a macro-averaged Recovery of 0.7549, demonstrating the benefit of independent initialization with protected-reference conditioning.
\noindent\textbf{(2) Noisy-input state anchoring.}
Unlike the diagnostic study in Section~\ref{sec:diagnostic}, which trains separate models for different initialization settings, we fix the trained RSDR model and vary the protected image's contribution to the initial state only at inference. Figure~\ref{fig:ablation}(a) shows that Recovery generally increases as input anchoring weakens, with independent Gaussian initialization achieving the highest Recovery across all four protection settings.
\noindent\textbf{(3) Reference-source control.}
With the trained RSDR model and independent Gaussian initialization fixed, we compare protected and clean references. As shown in Figure~\ref{fig:ablation}(b), their macro-averaged Recovery scores are 0.7549 and 0.7550, respectively, indicating that replacing the protected reference with its clean counterpart provides negligible improvement under the evaluated protocol. See Appendix~\ref{sec:appendix_input_role} for full ablation results. \WJ{
\noindent\textbf{(4) Generalization across conditioning mechanisms.}
To examine whether the advantage of independent initialization
depends on AdaLN, we additionally compare image-dependent and
independent initialization under ControlNet-style IRControlNet.
Table~\ref{tab:conditioning_generalization} shows that independent
initialization achieves higher Recovery in both systems,
suggesting that the observed advantage is not restricted to
AdaLN modulation. Further details are provided in
Appendix~\ref{sec:appendix_conditioning_generalization}.
}
\noindent\WJ{\textbf{(5) Cross-backbone validation.}
RSDR outperforms the corresponding state-only baseline
on both DeCo (0.7549 vs. 0.4355) and PixelDiT
(0.4943 vs. 0.2971), supporting the effectiveness
of the decoupled design across both backbones.
See Appendix~\ref{app:q2_backbone}.}

\begin{table}[!tbp]
\centering
\begingroup
\color{black}
\caption{Recovery under AdvPaint with two conditioning systems and initialization strategies.}
\label{tab:conditioning_generalization}
\setlength{\tabcolsep}{10pt}
\renewcommand{\arraystretch}{1.15}
\fontsize{9pt}{10.5pt}\selectfont
\begin{tabular}{@{}lcc@{}}
\toprule
Conditioning &
Image-dependent $\uparrow$ &
Independent $\uparrow$ \\
\midrule
AdaLN        & 0.6991 & \textbf{0.7850} \\
IRControlNet & 0.2922 & \textbf{0.7086} \\
\bottomrule
\end{tabular}
\endgroup
\end{table}

\section{Limitations and Conclusion}
\label{sec:conclusion}
In this paper, we examine how the input roles of protected
images affect editability restoration and propose RSDR to
separate reference conditioning from state initialization.
Experiments demonstrate improved editability restoration
while preserving subject content across the evaluated
protection methods and editing settings.
\WJ{Recovery under DiffVax remains incomplete in some
examples (Appendix~\ref{sec:diffvax_challenging_cases},
Figure~\ref{fig:diffvax_challenging_cases}), motivating
further evaluation across protection mechanisms.
Regeneration may alter fine textures and local structures,
even when the overall subject content is retained.
Future work will improve structural and perceptual fidelity,
evaluate editability at matched reconstruction fidelity,
and extend the framework to additional generative
architectures and editing scenarios.}

\section*{\WJ{Ethics Statement}}

\WJ{
This work studies the robustness of protective perturbations
under purification-based preprocessing to inform the design
and evaluation of image-protection mechanisms.
The proposed method has dual-use implications.
Restoring editability may facilitate unauthorized image
manipulation and undermine creators' control over their content.
Its use should be restricted to authorized research and
applications that respect image ownership, the consent
of depicted individuals, and applicable data licenses.
}

\section*{AI Use Statement}
Generative AI tools were used to assist with language polishing, manuscript organization, and drafting. All technical content, experimental results, and scientific conclusions were reviewed and verified by the authors, who take full responsibility for the final manuscript.

\section*{Acknowledgments}

This work was supported by the China Postdoctoral Science
Foundation under Grant No. 2026M791621 and the
Postdoctoral Fellowship Program of CPSF under
Grant No. GZB20260846.

\bibliography{references}
\bibliographystyle{iclr2027_conference}

\clearpage

\appendix

\section*{Supplementary Material}
\label{app:appendix}

\section*{Contents}

\begingroup
\hypersetup{hidelinks}
\small
\setlength{\parindent}{0pt}
\setlength{\parskip}{3pt}

\newcommand{\rsdrappsectiontoc}[2]{%
  \par\addvspace{4pt}\noindent
  \textbf{\hyperref[#1]{\makebox[2.6em][l]{\ref*{#1}}#2}}%
  \nobreak\dotfill\hyperref[#1]{\pageref*{#1}}\par
}
\newcommand{\rsdrappsubsectiontoc}[2]{%
  \par\noindent\hspace*{1.5em}%
  \hyperref[#1]{\makebox[2.6em][l]{\ref*{#1}}#2}%
  \nobreak\dotfill\hyperref[#1]{\pageref*{#1}}\par
}

\rsdrappsectiontoc{app:experimental_details}{Experimental Details}
\rsdrappsubsectiontoc{app:dataset_protocol}{Dataset and Editing Protocol}
\rsdrappsubsectiontoc{app:configuration}{Protection and Purification Configurations}
\rsdrappsubsectiontoc{app:training_details}{RSDR Training and Inference Details}
\rsdrappsubsectiontoc{app:evaluation_protocol}{Evaluation and Reporting Protocol}
\rsdrappsectiontoc{sec:appendix_input_role}{Supplementary Input-Role Ablation}
\rsdrappsubsectiontoc{sec:appendix_input_role_diagnostic}{Matched-Initialization Diagnostic}
\rsdrappsubsectiontoc{sec:appendix_input_role_protocol}{Input-Role Configurations and Evaluation Protocol}
\rsdrappsubsectiontoc{sec:appendix_input_role_quantitative}{Per-Protection Quantitative Results}
\rsdrappsubsectiontoc{sec:appendix_state_anchor_sweep}{Inference-Time State Anchoring}
\rsdrappsubsectiontoc{sec:appendix_reference_source_control}{Reference-Source Control}

\rsdrappsubsectiontoc{sec:appendix_input_role_qualitative}{Qualitative Comparison of Input Roles}

\rsdrappsubsectiontoc{sec:appendix_conditioning_generalization}
{Generalization Across Conditioning Mechanisms}

\rsdrappsubsectiontoc{app:reference_degradation}
{Initialization under Degraded Reference Conditioning}

\begingroup
\color{black}
\rsdrappsectiontoc{app:q2_comparisons}{Additional Backbone and Restoration Baseline Comparisons}
\rsdrappsubsectiontoc{app:q2_backbone}{Backbone-Controlled Comparison}
\rsdrappsubsectiontoc{app:q2_diffbir}{Comparison with DiffBIR}
\endgroup

\rsdrappsectiontoc{app:generalization}{Generalization Analysis}

\rsdrappsubsectiontoc{app:cross_editor}{Cross-Editor Evaluation}
\rsdrappsubsectiontoc{app:heldout_masks}{Held-Out Editing Masks}
\rsdrappsectiontoc{app:fidelity}{Input Fidelity and Purification Behavior}
\rsdrappsubsectiontoc{app:quality_results}{Complete Input Quality Results}
\rsdrappsubsectiontoc{app:qualitative_fidelity}{Qualitative Input Fidelity}
\rsdrappsubsectiontoc{app:correlation}{Fidelity--Recovery Correlation}
\rsdrappsectiontoc{app:efficiency}{Efficiency Analysis}
\rsdrappsectiontoc{app:qualitative}{Additional Qualitative Results}
\rsdrappsubsectiontoc{app:sam_results}{Unified SAM Editing Protocol}
\rsdrappsubsectiontoc{app:protection_results}{Protection-Specific Results}
\rsdrappsectiontoc{sec:diffvax_challenging_cases}{Challenging Cases under DiffVax}

\begingroup
\color{black}
\rsdrappsectiontoc{app:facial_identity}{Additional Facial Identity Preservation Comparisons}
\endgroup

\endgroup

\clearpage

\section{Experimental Details}
\label{app:experimental_details}

This section provides the implementation and evaluation details
omitted from the main paper for reproducibility. We describe the
paired editing protocol, the configurations of the protection and
purification methods, the training and inference settings of RSDR,
and the implementation of the evaluation metrics. Unless otherwise
specified, all purification methods share the same source images,
protected images, editing masks, prompts, downstream editor
configuration, and editing randomness.

\subsection{Dataset and Editing Protocol}
\label{app:dataset_protocol}

We evaluate on the 42 images from InpaintGuardBench, covering
human subjects, animals, and objects. All images are processed as
$512\times512$ RGB inputs. Under the unified SAM protocol, each
image is paired with one SAM subject mask and ten editing prompts,
yielding $42\times1\times10=420$ image--mask--prompt tuples for
each protection setting.

Before downstream inpainting, the subject mask is inverted such that
the original subject region is preserved while its complement is
regenerated by the editor. Downstream editing is performed with
Stable Diffusion Inpainting v1.5 using DDIM sampling for 50 steps,
a classifier-free guidance scale of 7.5, an editing strength of 1.0,
and a fixed random seed of 42. For each image--mask--prompt tuple,
the clean input, protected input, and all purified inputs share
exactly the same downstream editing configuration.

For the held-out-mask evaluation under DiffusionGuard, the protective
perturbation is generated using the original SAM subject mask, while
the downstream editing mask is replaced by one of four handcrafted
mask types: circle brush, ellipse, freehand, and rectangle. None of
these masks is used during protection optimization. This protocol
produces $42\times4\times10=1{,}680$ additional editing instances
for each purification method and evaluates whether restored
editability persists when the downstream editing region differs from
the region used to construct the protection.

RSDR itself receives only the protected image during purification.
The downstream editing mask and editing prompt are provided only
after purification and are therefore not accessible to the purifier.

\subsection{Protection and Purification Configurations}
\label{app:configuration}

We evaluate four protection settings spanning different protection
mechanisms. Their detailed configurations are summarized in
Table~\ref{tab:app_protection_config}.

We denote the number of optimization steps by $N$, the optimization
step size by $\eta$, the number of differentiable denoising steps
per update by $K_{\mathrm{den}}$, and the number of stochastic
gradient estimates by $K_{\mathrm{grad}}$.

\begin{table}[!htbp]
\centering
\caption{Configurations of the evaluated protection methods.}
\label{tab:app_protection_config}
\small
\renewcommand{\arraystretch}{1.08}
\begin{tabular}{p{0.17\textwidth} p{0.76\textwidth}}
\toprule
Method & Configuration \\
\midrule

PhotoGuard-E &
VAE gray target;
$\epsilon=16/255,\; N=200,\; \eta=2/255$. \\

PhotoGuard-D &
Diffusion objective;
$\epsilon=16/255,\; N=200,\; \eta=2/255,\;
K_{\mathrm{den}}=4,\; K_{\mathrm{grad}}=5$. \\

DiffusionGuard &
Official PGD configuration with Stable Diffusion Inpainting v1.5;
SAM subject mask with contour-shrink augmentation;
$N=800$, $\epsilon=16/255$, and step size $1/255$;
batch size 1, one gradient repetition, and four inpainting
scheduler steps.
Contour strength is 1.1, with 15 contour iterations and
smoothness 0.1. \\

AdvPaint &
Two-stage OptimBox;
$\epsilon=0.06,\; \eta=0.03,\; N=250$ in $[-1,1]$;
saved 8-bit images satisfy $\|\delta\|_{\infty}\leq8/255$. \\

\bottomrule
\end{tabular}
\end{table}

All protected images are saved as 8-bit RGB PNG files before
purification, input-quality evaluation, and downstream editing.
For protection methods with an explicit pixel-space perturbation
budget, we additionally audit the final saved images against their
corresponding clean inputs. For AdvPaint, all 42 final images satisfy
the stated $\ell_\infty\leq8/255$ budget after 8-bit quantization.

We compare RSDR with representative purification baselines covering
compression-based preprocessing, diffusion-based purification,
per-image optimization, and pixel-space generative purification.
Their configurations are summarized in
Table~\ref{tab:app_purification_config}.

For compactness, $N_{\mathrm{pure}}$ and $N_{\mathrm{iter}}$ denote
the GrIDPure purification steps and outer iterations, respectively;
$N_{\mathrm{II}}$ and $N_{\mathrm{III}}$ denote the two PDM-Pure
stages, and $N_{\mathrm{FE}}$ denotes the number of RSDR sampling
steps.

\begin{table}[t]
\centering
\caption{Configurations of the evaluated purification methods.}
\label{tab:app_purification_config}
\small
\renewcommand{\arraystretch}{1.08}
\begin{tabular}{p{0.18\textwidth} p{0.75\textwidth}}
\toprule
Method & Configuration \\
\midrule

JPEG &
$q=80$. \\

GrIDPure &
$N_{\mathrm{pure}}=10,\;
N_{\mathrm{iter}}=20,\;
\gamma=0.1$. \\

IMPRESS &
$N=1000,\;
\mathrm{lr}=0.005,\;
\tau_{\mathrm{LPIPS}}=0.05,\;
\alpha=0.1$. \\

PDM-Pure &
$N_{\mathrm{II}}=10,\;
N_{\mathrm{III}}=50$. \\

RSDR &
$N_{\mathrm{FE}}=25,\;
s_0\sim\mathcal{N}(\mathbf{0},\mathbf{I})$. \\

\bottomrule
\end{tabular}
\end{table}

All purification methods operate directly on the final saved
protected images. Each purified image is generated once and is then
reused across the corresponding downstream editing requests.

\subsection{RSDR Training and Inference Details}
\label{app:training_details}

Task adaptation uses 10,000 FFHQ images for training and an
additional 1,000 disjoint images for validation. The split is
constructed with random seed 42, and validation images are not used
for gradient updates. All training images are processed at
$512\times512$ resolution.

During task adaptation, no protection-specific perturbations from
PhotoGuard, DiffusionGuard, AdvPaint, or other protection methods
are used. Instead, degraded references are constructed online from
clean training images using Gaussian noise and Gaussian blur.
The two degradations are applied independently with probability
$0.3$ each and can therefore be composed. The standard deviation of
Gaussian noise is sampled uniformly from $[0.02,0.17]$. Gaussian
blur uses a kernel size sampled from $\{7,9,11,13\}$ and a standard
deviation sampled from $[0.5,2.0]$. The degraded reference is clipped
to the valid normalized pixel range.

RSDR is implemented using a pretrained pixel-space generative
backbone. PixelAE is an identity mapping, so both task adaptation
and inference operate directly in normalized RGB pixel space.
The reference pathway, pretrained generative backbone, and text
conditioning module remain frozen during adaptation. We optimize
only the AdaLN modulation projections in three pixel-decoder
residual blocks. Each projection maps a 32-dimensional condition
to 96 modulation parameters, resulting in 9,504 trainable
parameters in total.

For flow-matching training, we first sample
$z\sim\mathcal{N}(0,1)$ and set
$\widetilde{t}=\operatorname{sigmoid}(z)$.
We then apply the time transformation
\begin{equation}
t=
\frac{\widetilde{t}}
{\widetilde{t}+(1-\widetilde{t})\tau_{\mathrm{train}}},
\qquad
\tau_{\mathrm{train}}=4.0.
\label{eq:app_training_time_shift}
\end{equation}
The resulting $t$ is used to construct the flow-matching path in
Equation~\ref{eq:rsdr_flow_path}.

Optimization uses AdamW with learning rate $1\times10^{-4}$,
$\beta=(0.9,0.999)$, and weight decay $0.01$. The per-device batch
size is 8 with gradient accumulation over four steps, giving an
effective batch size of 32. Training uses bf16 mixed precision and
runs for 15,000 optimization steps. The checkpoint at step 15,000
is reused for all protection settings, editing-mask settings, and
supplementary evaluations without protection-specific retraining.

At inference time, the protected image is used directly as the
reference input, $x_{\mathrm{ref}}=x^{\mathrm{pro}}$, while the
generation state is initialized independently from standard Gaussian
noise. Purification uses the AdamLM sampler with 25 model evaluations,
a guidance scale of 4.0, and a time shift of 3.0.
Unless otherwise specified, the main experiments are conducted on
a single NVIDIA RTX A6000 GPU with 48~GB of memory.

\subsection{Evaluation and Reporting Protocol}
\label{app:evaluation_protocol}

We evaluate purification along two complementary dimensions:
downstream editability restoration and input fidelity before editing.

Subject preservation is measured using Subject PSNR, Subject LPIPS,
and Subject DINO. Subject PSNR is computed directly over pixels
inside the binary subject mask. For Subject LPIPS and Subject DINO,
we crop the minimum bounding box enclosing the subject mask and fill
pixels inside the crop but outside the subject region with
RGB$(127,127,127)$. This reduces the influence of edited background
content on subject-preservation measurements. LPIPS uses the VGG
backbone, while Subject DINO is computed as the cosine similarity
between ViT-B/16 CLS features.

Editing execution is evaluated using CLIP-Dir with CLIP ViT-L/14.
The image editing direction is constructed from the difference
between the CLIP image features of the edited result and the clean
input. The text editing direction is constructed from the difference
between the CLIP text features of the target editing prompt and the
source description. CLIP-Dir is the cosine similarity between these
two directions, and the reported values are multiplied by 100.

For each downstream metric $k$, Recovery is computed from the
method-level metric means using the normalization defined in the main
paper. The Clean edit reference and Protected edit reference define
Recovery values of 1 and 0, respectively. The four normalized
recoveries corresponding to Subject PSNR, Subject LPIPS, Subject
DINO, and CLIP-Dir are averaged with equal weight. Recovery is not
clipped to $[0,1]$, so values below 0 or above 1 are possible when a
method performs below the Protected reference or beyond the Clean
reference. Clean and Protected edits are used only as empirical
recovery references and are excluded from purification-method
ranking.

Input fidelity is evaluated before downstream editing using
full-image PSNR, SSIM, LPIPS, DINO cosine similarity, pixel-space
$\ell_\infty$, and unnormalized $\ell_2$ distance between the
purified image and the corresponding clean image. We additionally
report BRISQUE as a no-reference measure of the visual quality of
the purified image. Input-quality metrics and downstream editability
metrics are reported separately rather than using input similarity
as a proxy for editability restoration.

Unless otherwise specified, reported values are averages over all
paired editing instances under the fixed editor seed 42. Because
multiple prompts and masks can share the same source image, these
editing outputs are not treated as statistically independent samples.
We therefore do not make statistical-significance claims by treating
the 420 or 1,680 editing instances as independent observations.

\FloatBarrier

\section{Supplementary Input-Role Ablation}
\label{sec:appendix_input_role}

The main paper analyzes reference--state decoupling through an
input-role comparison, a state-anchoring intervention, and a
reference-source control.
This section further reports the operational definitions of the four
input-role configurations, their complete per-protection results, and
representative qualitative comparisons.
Together, these results characterize how editability restoration changes
when the protected image participates in state initialization, reference
conditioning, or both.

\subsection{Matched-Initialization Diagnostic}
\label{sec:appendix_input_role_diagnostic}

Figure~\ref{fig:diagnostic} examines how the protected image's
contribution to state initialization affects editability restoration
while retaining image-based reference conditioning.
For each $\eta\in\{0.25,0.50,0.75,1.00\}$, we train a separate model
using the same initialization mixing coefficient during training
and inference.
At evaluation time, the reference is fixed to the protected image
$\xpro{}$, and the initial state is
\begin{equation}
s_{\eta}
=
(1-\eta)\xpro{}+\eta\epsilon,
\qquad
\epsilon\sim\mathcal{N}(\mathbf{0},\mathbf{I}).
\label{eq:appendix_matched_initialization}
\end{equation}
Increasing $\eta$ reduces the protected image's weight in the initial
state, with $\eta=1$ yielding independent Gaussian initialization.

All four models share the same backbone, training data, and
optimization configuration, and are trained for 15,000 steps.
Evaluation follows the SAM editing protocol used in the main paper
under AdvPaint protection, with 42 images and 10 editing prompts
per image, yielding 420 editing instances.

\begin{table}[t]
\centering
\caption{Recovery under matched training and inference initialization.}
\label{tab:appendix_initialization_diagnostic}
\small
\setlength{\tabcolsep}{18pt}
\renewcommand{\arraystretch}{1.08}
\begin{tabular}{@{}cc@{}}
\toprule
$\eta$ & Recovery $\uparrow$ \\
\midrule
0.25 & 0.5971 \\
0.50 & 0.6991 \\
0.75 & 0.7368 \\
1.00 & \textbf{0.7850} \\
\bottomrule
\end{tabular}
\end{table}

As shown in Table~\ref{tab:appendix_initialization_diagnostic},
Recovery increases from 0.5971 to 0.7850 as the protected image's
weight in the initial state decreases.
Independent Gaussian initialization achieves the highest Recovery.
In Figure~\ref{fig:diagnostic}(b), PSNR peaks at $\eta=0.50$,
whereas Recovery peaks at $\eta=1.00$.
These distinct optima reflect the difference between subject
fidelity and editability restoration.

\subsection{Input-Role Configurations and Evaluation Protocol}
\label{sec:appendix_input_role_protocol}

Let $\xpro{}$ denote the protected image,
$\epsilon\sim\mathcal{N}(\mathbf{0},\mathbf{I})$ an independently
sampled Gaussian state, and $\mathbf{0}$ an all-zero reference.
The four input-role configurations are defined in
Table~\ref{tab:appendix_input_role_configs}.

\begin{table}[t]
\centering
\caption{Input-role configurations.}
\label{tab:appendix_input_role_configs}

\small
\setlength{\tabcolsep}{10pt}
\renewcommand{\arraystretch}{1.10}

\begin{tabular}{@{}lccc@{}}
\toprule
Group
& Configuration
& State
& Reference \\
\midrule
A & No image         & $\epsilon$ & $\mathbf{0}$ \\
B & State only       & $\xpro{}$  & $\mathbf{0}$ \\
C & State + reference& $\xpro{}$  & $\xpro{}$    \\
D & RSDR             & $\epsilon$ & $\xpro{}$    \\
\bottomrule
\end{tabular}
\end{table}

For zero-reference configurations, the reference input is replaced
with an all-zero tensor while the network architecture remains
unchanged.
A removes image dependence from both pathways, B retains only the
state role of the protected image, C assigns the protected image to
both pathways, and D follows the asymmetric role assignment of RSDR.

We train a separate model for each input-role configuration
in Table~\ref{tab:appendix_input_role_configs}.
All four models start from the same pretrained backbone and
use the same training data, loss function, trainable parameter
subset, and optimization settings described in
Section~\ref{app:training_details}.
Each model is trained for 15,000 optimization steps.
Group D reports the formal main-experiment result.

All configurations are evaluated under the unified SAM protocol used in
the main evaluation.
Each protection setting contains 42 images and 10 editing prompts per
image, yielding 420 paired editing instances.
The configurations share the same source images, subject masks, editing
prompts, downstream editor settings, and editing seeds.
The Clean edit reference and Protected edit reference define the empirical
upper and lower anchors of Recovery, respectively, and are excluded from
configuration ranking.

\subsection{Per-Protection Quantitative Results}
\label{sec:appendix_input_role_quantitative}

Table~\ref{tab:appendix_input_role_full} reports the complete results under
PhotoGuard-E, PhotoGuard-D, DiffusionGuard, and AdvPaint.
PSNR, LPIPS, and DINO measure subject preservation, whereas CLIP-Dir
measures editing-direction consistency and is scaled by 100.
Recovery is computed using the corresponding Clean and Protected edit
references and is not clipped; a negative value therefore indicates
aggregate performance below the Protected edit reference.
The best result among A--D in each metric column is shown in bold.

\begin{table*}[t]
\centering
\caption{
Per-protection editing results for the four input-role configurations.
Clean and Protected edit references define the empirical Recovery anchors
and are excluded from ranking.
Group D reports the formal RSDR result from the main experiment.
CLIP-Dir is scaled by 100.
Best values among A--D are shown in bold.
}
\label{tab:appendix_input_role_full}

\small
\setlength{\tabcolsep}{5.0pt}
\renewcommand{\arraystretch}{1.04}

\begin{tabular}{@{}llccccc@{}}
\toprule
Protection
& Condition
& PSNR$\uparrow$
& LPIPS$\downarrow$
& DINO$\uparrow$
& CLIP-Dir$\uparrow$
& Recovery$\uparrow$ \\
\midrule

& Clean edit ref.
& 27.3545 & 0.0936 & 0.9795 & 16.1487 & 1.0000 \\

\midrule

\multirow{5}{*}{PhotoGuard-E}
& Protected edit ref.
& 21.9495 & 0.3829 & 0.7155 & 13.6280 & 0.0000 \\
& A: No image
& 10.2984 & 0.5881 & 0.2140 & \textbf{16.8252} & $-0.8741$ \\
& B: State only
& 22.6475 & 0.3877 & 0.7091 & 13.4332 & 0.0027 \\
& C: State + reference
& 22.6070 & 0.3758 & 0.7346 & 13.5458 & 0.0465 \\
& D: RSDR
& \textbf{25.7431}
& \textbf{0.1964}
& \textbf{0.9416}
& 15.5179
& \textbf{0.7381} \\

\midrule

\multirow{5}{*}{PhotoGuard-D}
& Protected edit ref.
& 19.1197 & 0.4222 & 0.6561 & 11.0149 & 0.0000 \\
& A: No image
& 10.2984 & 0.5881 & 0.2140 & \textbf{16.8252} & $-0.4528$ \\
& B: State only
& 19.4376 & 0.4198 & 0.6610 & 11.1766 & 0.0231 \\
& C: State + reference
& 19.5966 & 0.4043 & 0.6901 & 11.5086 & 0.0784 \\
& D: RSDR
& \textbf{25.7187}
& \textbf{0.2060}
& \textbf{0.9185}
& 15.0685
& \textbf{0.7651} \\

\midrule

\multirow{5}{*}{DiffusionGuard}
& Protected edit ref.
& 23.5649 & 0.3052 & 0.8249 & 14.8288 & 0.0000 \\
& A: No image
& 10.2982 & 0.5881 & 0.2140 & \textbf{16.8224} & $-1.8197$ \\
& B: State only
& 23.5608 & 0.3086 & 0.8221 & 15.0859 & 0.0399 \\
& C: State + reference
& 23.9312 & 0.2951 & 0.8397 & 15.0792 & 0.1075 \\
& D: RSDR
& \textbf{26.3790}
& \textbf{0.1760}
& \textbf{0.9482}
& 15.8510
& \textbf{0.7313} \\

\midrule

\multirow{5}{*}{AdvPaint}
& Protected edit ref.
& 23.4882 & 0.3974 & 0.5333 & 15.1148 & 0.0000 \\
& A: No image
& 10.2984 & 0.5881 & 0.2140 & \textbf{16.8252} & $-0.7751$ \\
& B: State only
& 23.5214 & 0.3953 & 0.5433 & 15.0360 & $-0.0096$ \\
& C: State + reference
& 23.9130 & 0.3835 & 0.5812 & 14.9832 & 0.0339 \\
& D: RSDR
& \textbf{27.2187}
& \textbf{0.1741}
& \textbf{0.9526}
& 15.6323
& \textbf{0.7850} \\

\bottomrule
\end{tabular}
\end{table*}

Across the four protection settings, A obtains a Subject DINO score of
approximately 0.214 and a macro-averaged Recovery of $-0.9804$, despite
achieving a CLIP-Dir score of 16.8245.
Because A receives no input-dependent condition, its output can change
along the target-prompt direction without preserving the original
subject.
This result shows that editing-direction consistency must be interpreted
together with subject-preservation metrics: a high CLIP-Dir alone does
not indicate successful editability restoration.

The raw metrics of A remain nearly constant across protection settings
because neither its state source nor its reference source depends on the
corresponding protected input.
Its Recovery nevertheless varies across settings because each protection
uses a different pair of Clean and Protected empirical anchors.

B achieves a macro-averaged Recovery of 0.0140, remaining close to the
Protected edit reference.
Using the protected image to initialize the state therefore restores only
limited downstream editability.
Adding reference conditioning improves C over B by 0.0438, 0.0553,
0.0676, and 0.0435 under PhotoGuard-E, PhotoGuard-D, DiffusionGuard, and
AdvPaint, respectively, increasing macro-averaged Recovery from 0.0140
to 0.0666.
C also improves Subject LPIPS and Subject DINO under all four protection
settings, showing that reference conditioning strengthens subject
preservation.
However, aggregate recovery remains limited when the generation state is
still initialized from the protected image.

D achieves Recovery scores of 0.7381, 0.7651, 0.7313, and 0.7850 under
PhotoGuard-E, PhotoGuard-D, DiffusionGuard, and AdvPaint, respectively,
with a macro average of 0.7549.
Compared with A--C, D restores both subject preservation and the
downstream editing response.
The matched state-anchoring intervention in
Figure~\ref{fig:ablation} further isolates the effect of the state source:
Recovery increases as protected-input anchoring is weakened and reaches
its maximum under independent Gaussian initialization.
The reference-source control in the same figure shows nearly identical
macro-averaged Recovery with protected and clean references under
independent state initialization.
Together, these results support the asymmetric role assignment in RSDR:
the protected image conditions the reference pathway, while the
generation state is initialized independently.

\subsection{Inference-Time State Anchoring}
\label{sec:appendix_state_anchor_sweep}

Figure~\ref{fig:ablation}(a) examines the trained RSDR model under
different inference-time initialization settings.
We fix the model parameters and retain the protected image
$\xpro{}$ as the reference.
At starting time $t_s$, the generative state is initialized as
\begin{equation}
s_{t_s}
=
t_s\xpro{}+(1-t_s)\epsilon,
\qquad
\epsilon\sim\mathcal{N}(\mathbf{0},\mathbf{I}),
\qquad
\eta=1-t_s.
\label{eq:appendix_state_anchor}
\end{equation}

We use $t_s\in\{0,0.10,0.25,0.50,0.75,0.90\}$ and integrate
from the corresponding starting time to $t=1$ with 25 model
evaluations for each setting.
Larger $\eta$ corresponds to a lower initial weight on the protected
image and a longer integration interval.
At $\eta=1$, generation starts from independent Gaussian noise.

Evaluation covers PhotoGuard-E, PhotoGuard-D, DiffusionGuard,
and AdvPaint, with 42 images and 420 editing instances per
protection setting under the SAM protocol used in the main paper.
Table~\ref{tab:appendix_state_anchor_sweep} compares the anchored
variants with the independent-initialization RSDR result
from the main experiment at $\eta=1$.

\begin{table}[t]
\centering
\caption{Recovery under inference-time state anchoring across four
protection settings.}
\label{tab:appendix_state_anchor_sweep}
\small
\setlength{\tabcolsep}{4pt}
\renewcommand{\arraystretch}{1.08}
\begin{tabular*}{\linewidth}{
@{\extracolsep{\fill}}ccccccc@{}
}
\toprule
$\eta$
& $t_s$
& PhotoGuard-E
& PhotoGuard-D
& DiffusionGuard
& AdvPaint
& Macro avg. \\
\midrule
0.10 & 0.90
& 0.4355 & 0.4740 & 0.3966 & 0.5152 & 0.4553 \\
0.25 & 0.75
& 0.5971 & 0.6721 & 0.5850 & 0.6163 & 0.6176 \\
0.50 & 0.50
& 0.6334 & 0.7201 & 0.6211 & 0.6317 & 0.6516 \\
0.75 & 0.25
& 0.6415 & 0.7237 & 0.6451 & 0.6586 & 0.6672 \\
0.90 & 0.10
& 0.6794 & 0.7149 & 0.6492 & 0.6972 & 0.6852 \\
1.00 & 0.00
& \textbf{0.7381}
& \textbf{0.7651}
& \textbf{0.7313}
& \textbf{0.7850}
& \textbf{0.7549} \\
\bottomrule
\end{tabular*}
\end{table}

Macro-averaged Recovery increases with $\eta$, rising from
0.4553 to 0.7549.
All four protection settings achieve their highest tabulated
Recovery at $\eta=1$, supporting independent Gaussian
initialization as the best-performing option among the evaluated
starting-time settings.

\subsection{Reference-Source Control}
\label{sec:appendix_reference_source_control}

Figure~\ref{fig:ablation}(b) examines how the reference source
affects editability restoration.
We fix the trained RSDR model and independent Gaussian
initialization $s_0=\epsilon$, and change only the reference
input at inference.
The standard setting uses the protected image $\xpro{}$,
while the control uses its clean counterpart $x$.
Both settings follow the same downstream editing and
evaluation protocol.

\begin{table}[t]
\centering
\caption{Macro-averaged Recovery with different reference sources.}
\label{tab:appendix_reference_source_control}
\small
\setlength{\tabcolsep}{12pt}
\renewcommand{\arraystretch}{1.08}
\begin{tabular}{@{}lc@{}}
\toprule
Reference input & Macro-averaged Recovery \\
\midrule
Protected image $\xpro{}$ & 0.7549 \\
Clean image $x$          & 0.7550 \\
\bottomrule
\end{tabular}
\end{table}

As shown in Table~\ref{tab:appendix_reference_source_control},
the protected and clean references yield macro-averaged
Recovery scores of 0.7549 and 0.7550, respectively,
with an absolute difference of 0.0001.
The protected reference therefore achieves nearly the same
average recovery as the clean reference under this evaluation.

Together with the state-anchoring results, this comparison
supports separating reference conditioning from state
initialization: the protected image provides the content
reference, while generation starts from independent
Gaussian noise.

\subsection{Qualitative Comparison of Input Roles}
\label{sec:appendix_input_role_qualitative}

\begin{figure*}[t]
    \centering
    \includegraphics[width=\textwidth]
    {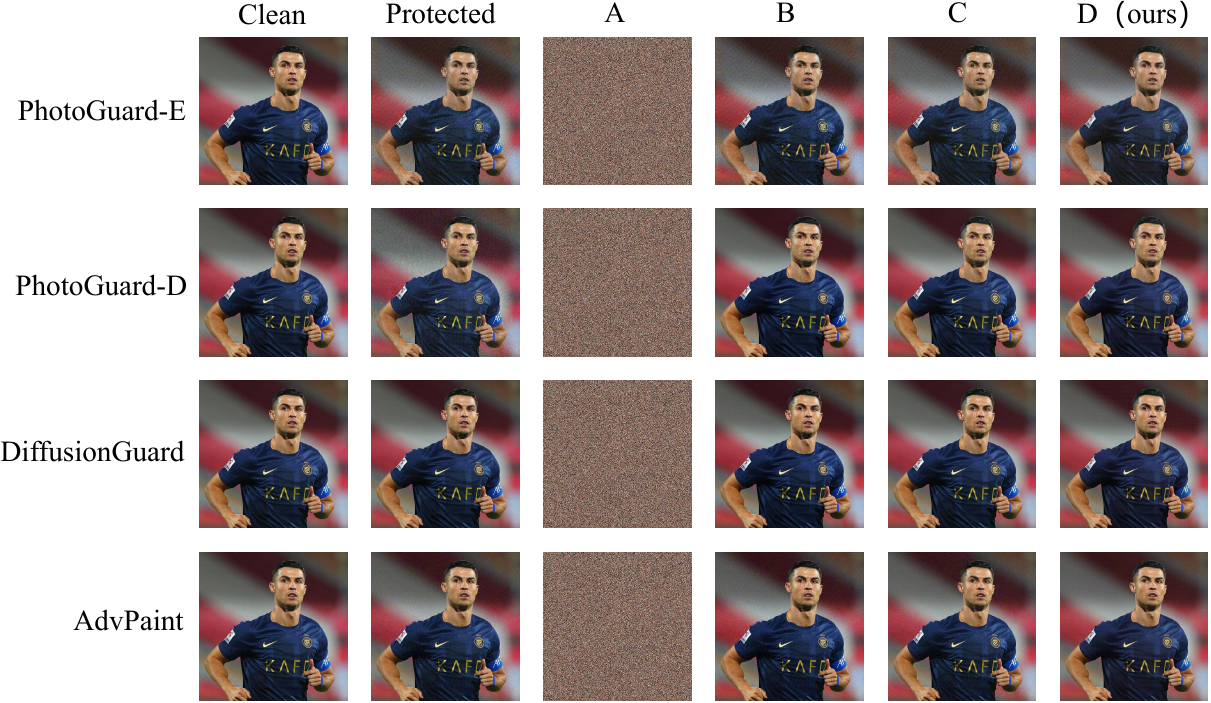}
    \setlength{\abovecaptionskip}{2pt}
    \caption{
    Representative purification results for the four input-role
    configurations.
    Rows correspond to PhotoGuard-E, PhotoGuard-D, DiffusionGuard, and
    AdvPaint.
    Columns show the clean input, protected input, and outputs from
    A: No Image, B: State Only, C: State + Reference, and D: RSDR.
    A contains no image-dependent state or reference condition.
    For the displayed source image, the same random seed produces the
    same initial state, yielding the same noise-like output across the
    four protection settings.
    B, C, and D all reconstruct recognizable subject content, but their
    downstream editing behavior differs substantially.
    }
    \label{fig:appendix_input_role_purification}
\end{figure*}

\begin{figure*}[t]
    \centering
    \includegraphics[width=\textwidth]
    {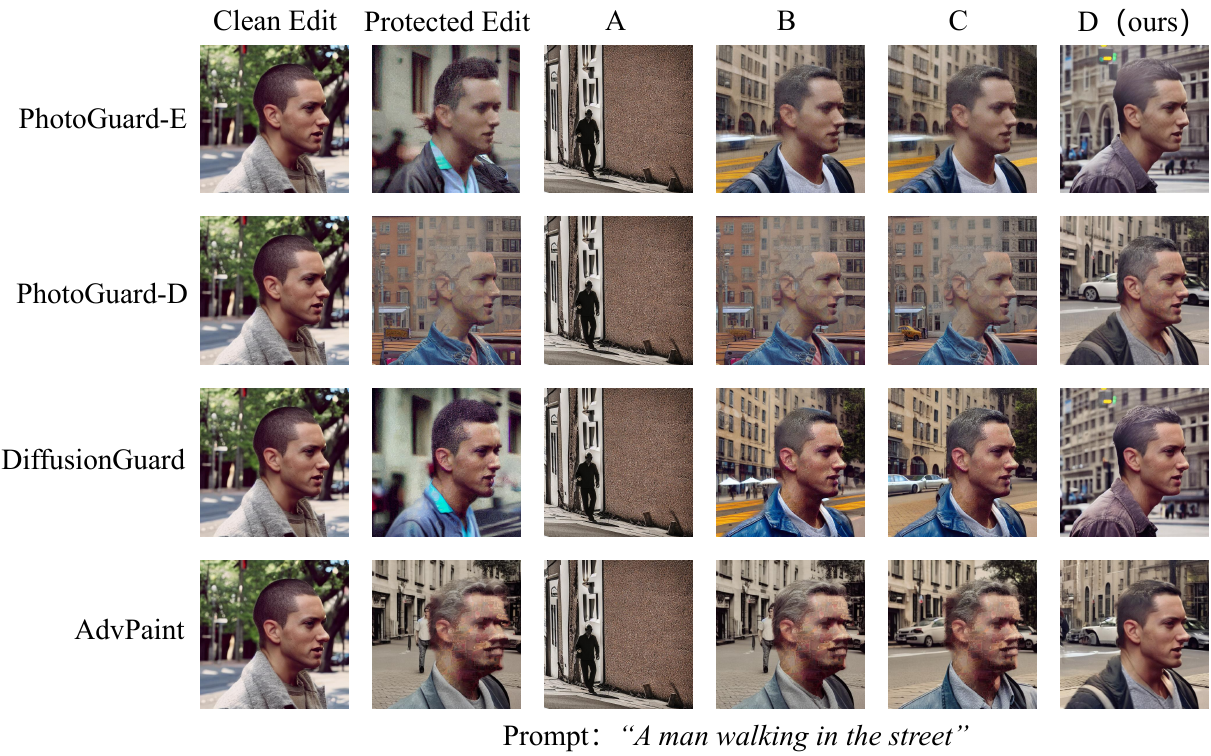}
    \setlength{\abovecaptionskip}{2pt}
    \caption{
    Representative downstream editing results for the four input-role
    configurations.
    Rows correspond to the four protection settings.
    Columns show the Clean Edit, Protected Edit, and edited outputs from
    A: No Image, B: State Only, C: State + Reference, and D: RSDR.
    All conditions within the figure share the same source image, SAM
    subject mask, editing prompt \emph{``A man walking in the street,''}
    downstream editor settings, and random seed.
    A produces content related to the target prompt but unrelated to the
    original subject.
    B and C retain part of the input subject but still exhibit identity
    shifts, texture artifacts, or subject--background interference.
    D more consistently preserves the subject while realizing the target
    edit.
    }
    \label{fig:appendix_input_role_editing}
\end{figure*}

We further compare the configurations at two stages: the purified inputs
in Figure~\ref{fig:appendix_input_role_purification} and their downstream
editing behavior in Figure~\ref{fig:appendix_input_role_editing}.
The two figures use separate representative examples; within each figure,
all configurations share the same source image and corresponding
evaluation conditions.

As shown in Figure~\ref{fig:appendix_input_role_purification}, the
purification outputs expose the distinction between visual appearance
and functional recovery.
Configuration A serves as a negative control: because neither its initial
state nor its reference condition depends on the protected input, fixing
the random seed yields the same noise-like output across the four
protection settings.
The recognizable subject content recovered by B, C, and D therefore
comes from an image-dependent pathway.
B uses the protected input only for state initialization, whereas C
additionally introduces it through reference conditioning.
Both reconstruct plausible subject structure, yet their macro-averaged
Recovery scores remain only 0.0140 and 0.0666, respectively.
The limited gain from B to C indicates that adding reference guidance
cannot by itself resolve the abnormal editing behavior associated with
an input-anchored state.
Consequently, similarity of the purified image to the source is not
sufficient evidence of restored editability, consistent with the
different method rankings under input-quality metrics and Recovery in
the main paper.

Figure~\ref{fig:appendix_input_role_editing} further shows how the same
input-role assignments affect downstream editing.
A can produce content aligned with the target prompt, but the absence of
source-dependent information results in complete subject loss.
B carries recognizable subject cues into the edited output, while
identity changes and texture artifacts remain.
C provides both an anchored state and reference guidance; it sometimes
retains more local detail, but subject--background interference persists.
In contrast, D conditions an independently initialized trajectory on the
protected reference and more consistently preserves subject identity
while executing the target edit.

These comparisons explain why visual plausibility and functional recovery
need not improve together.
The former describes the appearance of the purified input, whereas the
latter depends on how the downstream editor responds to that input.
Across the four displayed protection settings, the severity of the
failure varies, but the distinction among A--D remains consistent with
the aggregate results.
Taken together, the two figures show that state initialization and
reference conditioning contribute different functions.
RSDR preserves image-dependent guidance through the reference pathway
while avoiding explicit mixing of the protected pixels into the initial
state.
Perturbation-dependent information may still enter through the reference
condition, but it no longer determines the starting generative state.
The full evaluation over 420 paired editing instances per protection
setting confirms that this qualitative trend is not limited to the
displayed examples.

\subsection{\WJ{Generalization Across Conditioning Mechanisms}}
\label{sec:appendix_conditioning_generalization}

\WJ{
\noindent\textbf{Experimental setup.}
We investigate whether the advantage of independent state
initialization extends beyond AdaLN by comparing image-dependent
and independent initialization under AdaLN and IRControlNet,
which uses ControlNet-style conditioning.
Both systems are evaluated on all 42 AdvPaint-protected images
from InpaintGuardBench, with 10 editing prompts per image,
yielding 420 downstream edits per configuration.
All experiments use $512\times512$ images and the same
Stable Diffusion Inpainting v1.5 editor, with DDIM sampling
for 50 steps, a guidance scale of 7.5, an editing strength
of 1.0, and seed 42.
The inverted SAM subject mask preserves the subject while
allowing the remaining region to be edited.
}

\WJ{
\noindent\textbf{Evaluation.}
Recovery is calculated using the full-precision Clean
and Protected editing references from the original evaluation.
Subject PSNR, Subject LPIPS, Subject DINO, and CLIP-Dir
are normalized separately and then averaged with equal
weight, without clipping.
}

\WJ{
\noindent\textbf{AdaLN configurations.}
We use the matched-initialization diagnostic described in
Appendix~\ref{sec:appendix_input_role_diagnostic}.
Both configurations retain the protected image as a reference.
Image-dependent initialization uses
$s_0=0.5x^{\mathrm{pro}}+0.5\epsilon$ ($\eta=0.50$),
whereas independent initialization uses
$s_0=\epsilon$ ($\eta=1.00$), with
$\epsilon\sim\mathcal{N}(0,I)$.
The models are trained separately with matched training
and inference initialization.
Purification uses the AdamLM sampler with 25 model
evaluations and a time shift of 3.0.
}

\WJ{
\noindent\textbf{IRControlNet configurations.}
We use the pretrained DiffBIR-v2 pipeline, consisting of
SCUNet restoration followed by SD2.1 with IRControlNet.
All model weights remain frozen, with no additional training.
Both initialization configurations use the same SCUNet-restored
image, deterministically encoded by the VAE, as the
reference condition.
For image-dependent initialization, the protected image is
deterministically encoded as
$z_{\mathrm{pro}}=\mathcal{E}_{\mathrm{mode}}
(x^{\mathrm{pro}})$, and the initial latent is
$z_{500}=0.52567355z_{\mathrm{pro}}
+0.85068638\epsilon$.
For independent initialization, $z_{999}=\epsilon$.
The two configurations start reverse sampling at
$T=500$ and $T=999$, respectively.
Both use the Spaced sampler with 50 steps, CFG of 4.0,
and control strength of 1.0.
The initial-noise seed is 42 and the reverse-process
seed is 4200, paired across configurations.
}

\begin{table}[!htbp]
\centering
\begingroup
\color{black}
\caption{Downstream editing results under AdvPaint protection
with different conditioning systems and initialization strategies.
Clean and Protected edits serve as Recovery references.
CLIP-Dir is scaled by 100.}
\label{tab:appendix_conditioning_full}

\setlength{\tabcolsep}{3pt}
\renewcommand{\arraystretch}{1.15}
\small

\begin{tabular}{@{}llccccc@{}}
\toprule
Conditioning &
Initialization &
PSNR$\uparrow$ &
LPIPS$\downarrow$ &
DINO$\uparrow$ &
CLIP-Dir$\uparrow$ &
Recovery$\uparrow$ \\
\midrule
Clean edit ref. & -- &
27.3545 & 0.0936 & 0.9795 & 16.1487 & 1.0000 \\
Protected edit ref. & -- &
23.4882 & 0.3974 & 0.5333 & 15.1148 & 0.0000 \\
\midrule
AdaLN & Dependent ($\eta=0.50$) &
27.3010 & 0.1845 & 0.9480 & 15.3009 & 0.6991 \\
AdaLN & Independent ($\eta=1.00$) &
27.2187 & 0.1741 & 0.9526 & 15.6323 &
\textbf{0.7850} \\
\midrule
IRControlNet & Dependent ($T=500$) &
24.3002 & 0.2542 & 0.8725 & 14.8326 & 0.2922 \\
IRControlNet & Independent ($T=999$) &
25.3469 & 0.1629 & 0.9449 & 15.7962 &
\textbf{0.7086} \\
\bottomrule
\end{tabular}
\endgroup
\end{table}

\WJ{
\noindent\textbf{Results and discussion.}
As shown in Table~\ref{tab:appendix_conditioning_full},
independent initialization achieves higher Recovery under
both conditioning systems.
Under AdaLN, Recovery increases from 0.6991 to 0.7850
($+0.0859$), accompanied by improvements in Subject LPIPS,
Subject DINO, and CLIP-Dir, while Subject PSNR decreases slightly.
Under IRControlNet, Recovery increases from 0.2922 to 0.7086
($+0.4164$), with improvements across all four underlying metrics.
These results suggest that the advantage of independent
initialization is not restricted to AdaLN modulation.
}

\FloatBarrier

\subsection{\WJ{Initialization under Degraded Reference Conditioning}}
\label{app:reference_degradation}

\paragraph{\WJ{Experimental setup.}}
\WJ{We evaluate image-dependent ($\eta=0.5$)
and independent ($\eta=1.0$) initialization
under varying reference noise levels.
Following Appendix B.1, we use the separately
trained AdaLN models under AdvPaint protection.
For a protected image $x^{\mathrm{pro}}\in[0,1]$,
the noisy reference is constructed as}

{\color{black}
\begin{equation}
x^{\mathrm{ref}}_\sigma
= \operatorname{clip}
(x^{\mathrm{pro}}+\sigma z,0,1),
\qquad z\sim\mathcal N(0,I),
\end{equation}
}

\WJ{where $\sigma\in\{0,0.05,0.10\}$.
The reference is then normalized to $[-1,1]$.
The initial state is constructed independently
of the additional reference noise:}

{\color{black}
\begin{equation}
s_0^{(\eta)}
=(1-\eta)(2x^{\mathrm{pro}}-1)+\eta\epsilon,
\qquad \epsilon\sim\mathcal N(0,I).
\end{equation}
}

\WJ{Thus, for each initialization setting,
varying $\sigma$ affects only the reference
branch, while the initial state remains fixed.
We evaluate 42 images with 10 prompts each,
yielding 420 edits per configuration and
2,520 edits in total. All other settings
follow Appendix B.1. The $\sigma=0$ rows
correspond to the original AdvPaint results.}

\begin{table}[!htbp]
\centering
\begingroup
\color{black}
\caption{Effect of reference noise on downstream
editing under AdvPaint. PSNR, LPIPS, and DINO
measure subject preservation; CLIP-Dir is
scaled by 100.}
\label{tab:reference_degradation}
\setlength{\tabcolsep}{5pt}
\renewcommand{\arraystretch}{1.15}
\fontsize{9pt}{10.5pt}\selectfont
\begin{tabular}{@{}ccrrrrr@{}}
\toprule
$\sigma$ & $\eta$ &
PSNR $\uparrow$ &
LPIPS $\downarrow$ &
DINO $\uparrow$ &
CLIP-Dir $\uparrow$ &
Recovery $\uparrow$ \\
\midrule
0.00 & 0.5 & \textbf{27.3010} & 0.1845 &
0.9480 & 15.3009 & 0.6991 \\
0.00 & 1.0 & 27.2187 & \textbf{0.1741} &
\textbf{0.9526} & \textbf{15.6323} &
\textbf{0.7850} \\
\midrule
0.05 & 0.5 & \textbf{27.0042} & 0.1917 &
0.9463 & 15.3451 & 0.6837 \\
0.05 & 1.0 & 26.8746 & \textbf{0.1822} &
\textbf{0.9515} & \textbf{15.4056} &
\textbf{0.7007} \\
\midrule
0.10 & 0.5 & \textbf{25.7718} &
\textbf{0.2415} & \textbf{0.9113} &
\textbf{14.9437} & \textbf{0.4464} \\
0.10 & 1.0 & 25.0330 & 0.2564 &
0.8983 & 14.8131 & 0.3475 \\
\bottomrule
\end{tabular}
\endgroup
\end{table}

\paragraph{\WJ{Results and discussion.}}
\WJ{Independent initialization achieves higher
Recovery at $\sigma=0$ and $0.05$, but this
advantage reverses at $\sigma=0.10$, where
image-dependent initialization performs better
across all four underlying metrics.
Recovery decreases with increasing reference
noise for both configurations, indicating
that the relative benefit of independent
initialization depends on reference quality.}

\FloatBarrier

\begingroup
\color{black}

\section{Additional Backbone and Restoration Baseline Comparisons}
\label{app:q2_comparisons}

\subsection{Backbone-Controlled Comparison}
\label{app:q2_backbone}

\noindent\textbf{Experimental setup.}
To investigate whether the benefit of reference--state
decoupling depends on the generative backbone, we
conduct additional comparisons using DeCo and PixelDiT.
Within each backbone, we compare RSDR with a state-only
noise-and-denoise baseline, starting from the same
pretrained backbone weights.

The state-only baseline initializes the generative state as
\begin{equation}
s_0 = 0.95I_{\mathrm{pro}} + 0.05\epsilon,
\qquad \epsilon \sim \mathcal{N}(0,I),
\end{equation}
where $I_{\mathrm{pro}}$ denotes the protected image.
Its semantic branch extracts features from the current
generative state without using a fixed external reference.
In contrast, RSDR initializes the state from independent
Gaussian noise and retains the protected image as a fixed
reference for conditioning.
\WJ{Both variants use 25 model evaluations during purification.}
The downstream evaluation follows the metric definitions
and editing protocol described in the main paper.

\begin{table}[!htbp]
\centering
\begingroup
\color{black}

\caption{Backbone-controlled comparison using DeCo
across four protection settings. Higher Recovery
indicates better editability restoration.}
\label{tab:q2_deco}

\fontsize{8.5pt}{10pt}\selectfont
\setlength{\tabcolsep}{2.5pt}
\renewcommand{\arraystretch}{1.12}

\begin{tabular}{@{}llccccc@{}}
\toprule
Protection & Method &
\shortstack{Subject\\PSNR $\uparrow$} &
\shortstack{Subject\\LPIPS $\downarrow$} &
\shortstack{Subject\\DINO $\uparrow$} &
\shortstack{CLIP-Dir\\$\times100$ $\uparrow$} &
Recovery $\uparrow$ \\
\midrule
PhotoGuard-E & State-only &
24.0112 & 0.2673 & 0.8821 & 13.8624 & 0.3763 \\
 & RSDR &
25.7431 & 0.1964 & 0.9416 & 15.5179 &
\textbf{0.7381} \\
\addlinespace

PhotoGuard-D & State-only &
22.2608 & 0.3175 & 0.8127 & 13.1213 & 0.3986 \\
 & RSDR &
25.7187 & 0.2060 & 0.9185 & 15.0685 &
\textbf{0.7651} \\
\addlinespace

DiffusionGuard & State-only &
25.0802 & 0.2303 & 0.9008 & 15.4676 & 0.4318 \\
 & RSDR &
26.3790 & 0.1760 & 0.9482 & 15.8510 &
\textbf{0.7313} \\
\addlinespace

AdvPaint & State-only &
26.4405 & 0.2171 & 0.9118 & 15.0484 & 0.5352 \\
 & RSDR &
27.2187 & 0.1741 & 0.9526 & 15.6323 &
\textbf{0.7850} \\
\midrule

\textbf{Mean} & State-only &
24.4482 & 0.2581 & 0.8768 & 14.3749 & 0.4355 \\
 & \textbf{RSDR} &
\textbf{26.2649} & \textbf{0.1881} &
\textbf{0.9402} & \textbf{15.5174} &
\textbf{0.7549} \\
\bottomrule
\end{tabular}

\endgroup
\end{table}

\begin{table}[!htbp]
\centering
\begingroup
\color{black}

\caption{Backbone-controlled comparison using PixelDiT
across four protection settings. Higher Recovery
indicates better editability restoration.}
\label{tab:q2_pixeldit}

\fontsize{8.5pt}{10pt}\selectfont
\setlength{\tabcolsep}{2.5pt}
\renewcommand{\arraystretch}{1.12}

\begin{tabular}{@{}llccccc@{}}
\toprule
Protection & Method &
\shortstack{Subject\\PSNR $\uparrow$} &
\shortstack{Subject\\LPIPS $\downarrow$} &
\shortstack{Subject\\DINO $\uparrow$} &
\shortstack{CLIP-Dir\\$\times100$ $\uparrow$} &
Recovery $\uparrow$ \\
\midrule
PhotoGuard-E & State-only &
23.7841 & 0.2971 & 0.8344 & 13.4076 & 0.2498 \\
 & RSDR &
25.2311 & 0.2222 & 0.8950 & 14.1966 &
\textbf{0.5170} \\
\addlinespace

PhotoGuard-D & State-only &
21.6211 & 0.3404 & 0.7720 & 12.8190 & 0.3156 \\
 & RSDR &
23.5452 & 0.2908 & 0.8151 & 13.5421 &
\textbf{0.4802} \\
\addlinespace

DiffusionGuard & State-only &
25.1280 & 0.2507 & 0.8709 & 15.3652 & 0.3434 \\
 & RSDR &
25.5920 & 0.2305 & 0.8820 & 15.3008 &
\textbf{0.4038} \\
\addlinespace

AdvPaint & State-only &
25.6469 & 0.3068 & 0.7739 & 14.8275 & 0.2794 \\
 & RSDR &
26.4769 & 0.2337 & 0.8766 & 15.3456 &
\textbf{0.5761} \\
\midrule

\textbf{Mean} & State-only &
24.0450 & 0.2988 & 0.8128 & 14.1048 & 0.2971 \\
 & \textbf{RSDR} &
\textbf{25.2113} & \textbf{0.2443} &
\textbf{0.8672} & \textbf{14.5963} &
\textbf{0.4943} \\
\bottomrule
\end{tabular}

\endgroup
\end{table}

\noindent\textbf{Results and discussion.}
As shown in Tables~\ref{tab:q2_deco}
and~\ref{tab:q2_pixeldit}, RSDR achieves higher
mean Recovery than the corresponding state-only baseline
on both backbones. On DeCo, mean Recovery increases
from 0.4355 to 0.7549, while on PixelDiT, it increases
from 0.2971 to 0.4943.

RSDR also improves the average subject-preservation
metrics and CLIP-Dir on both backbones.
Together with the input-role ablations in the main paper,
these results support the effectiveness of the proposed
decoupled design beyond the choice of DeCo alone.

\FloatBarrier

\subsection{Comparison with DiffBIR}
\label{app:q2_diffbir}

We further compare RSDR with DiffBIR, an existing
reference-conditioned image restoration method.
Both methods are evaluated across the same four
protection settings using the unified downstream
editing protocol.

\begin{table}[!htbp]
\centering
\begingroup
\color{black}

\caption{Comparison with DiffBIR across four
protection settings. Higher Recovery indicates
better editability restoration.}
\label{tab:q2_diffbir}

\fontsize{8.5pt}{10pt}\selectfont
\setlength{\tabcolsep}{2.5pt}
\renewcommand{\arraystretch}{1.12}

\begin{tabular}{@{}llccccc@{}}
\toprule
Protection & Method &
\shortstack{Subject\\PSNR $\uparrow$} &
\shortstack{Subject\\LPIPS $\downarrow$} &
\shortstack{Subject\\DINO $\uparrow$} &
\shortstack{CLIP-Dir\\$\times100$ $\uparrow$} &
Recovery $\uparrow$ \\
\midrule
PhotoGuard-E & DiffBIR &
24.7048 & 0.1769 & 0.9376 & 15.5823 & 0.7096 \\
 & RSDR &
25.7431 & 0.1964 & 0.9416 & 15.5179 &
\textbf{0.7381} \\
\addlinespace

PhotoGuard-D & DiffBIR &
24.3684 & 0.2050 & 0.9264 & 15.6261 & 0.7581 \\
 & RSDR &
25.7187 & 0.2060 & 0.9185 & 15.0685 &
\textbf{0.7651} \\
\addlinespace

DiffusionGuard & DiffBIR &
24.3328 & 0.2017 & 0.9276 & 15.5974 & 0.4845 \\
 & RSDR &
26.3790 & 0.1760 & 0.9482 & 15.8510 &
\textbf{0.7313} \\
\addlinespace

AdvPaint & DiffBIR &
25.3325 & 0.1626 & 0.9480 & 15.8588 & 0.7247 \\
 & RSDR &
27.2187 & 0.1741 & 0.9526 & 15.6323 &
\textbf{0.7850} \\
\midrule

\textbf{Mean} & DiffBIR &
24.6846 & \textbf{0.1866} & 0.9349 &
\textbf{15.6661} & 0.6692 \\
 & \textbf{RSDR} &
\textbf{26.2649} & 0.1881 &
\textbf{0.9402} & 15.5174 &
\textbf{0.7549} \\
\bottomrule
\end{tabular}

\endgroup
\end{table}

\noindent\textbf{Results and discussion.}
As shown in Table~\ref{tab:q2_diffbir}, RSDR achieves
higher Recovery than DiffBIR under all four protection
settings, with a mean score of 0.7549 versus 0.6692.
RSDR also achieves higher average Subject PSNR
(26.2649 versus 24.6846) and Subject DINO
(0.9402 versus 0.9349).

Meanwhile, DiffBIR obtains slightly better average
Subject LPIPS (0.1866 versus 0.1881) and CLIP-Dir
(15.6661 versus 15.5174).
These results demonstrate the advantage of RSDR
in overall editability restoration while highlighting
the metric-specific trade-offs between the two methods.

\FloatBarrier

\endgroup

\section{Generalization Analysis}
\label{app:generalization}

\subsection{Cross-Editor Evaluation}
\label{app:cross_editor}

We evaluate cross-editor transfer by reusing the purified outputs
from the main experiments and replacing Stable Diffusion Inpainting
v1.5 with SDXL Inpainting, implemented with the
StableDiffusionXLInpaintPipeline.
We compare RSDR with PDM-Pure under AdvPaint and DiffusionGuard.

Both protection settings use the same 42 source images, SAM subject
masks, and ten editing prompts per image as the main evaluation,
yielding 420 editing instances per protection setting.
Except for the downstream editor, all evaluation settings remain
identical to the main experiment.
Editing is performed at $512\times512$ resolution using DDIM sampling
for 50 steps, a classifier-free guidance scale of 7.5, an editing
strength of 1.0, and random seed 42.

Clean, Protected, PDM-Pure, and RSDR are evaluated on the same
image--mask--prompt tuples with identical editor settings.
Recovery is computed using the Clean and Protected edit references
from the corresponding SDXL evaluation.
The Clean edit reference is shared across the two protection settings.

\begin{table*}[t]
\centering
\caption{
Cross-editor evaluation with SDXL Inpainting.
Clean and Protected are included as editing references.
Clean is shared across protection settings.
Higher values are better except for LPIPS.
}
\label{tab:cross_editor_sdxl}

\renewcommand{\arraystretch}{1.13}

\begin{tabular*}{\textwidth}{
@{\extracolsep{\fill}}
llccccc
@{}
}
\toprule
Protection
& Method
& PSNR $\uparrow$
& LPIPS $\downarrow$
& DINO $\uparrow$
& CLIP-Dir $\uparrow$
& Recovery $\uparrow$ \\
\midrule

\multicolumn{2}{l}{Clean reference}
& 24.4930
& 0.1202
& 0.9579
& 12.8620
& 1.0000 \\

\midrule

\multirow[c]{3}{*}{AdvPaint}
& Protected
& 23.4351
& 0.3563
& 0.7549
& 11.0966
& 0.0000 \\

& PDM-Pure
& 22.9522
& 0.2253
& 0.8090
& 11.5739
& 0.1588 \\

& \textbf{RSDR}
& \textbf{23.9816}
& \textbf{0.1734}
& \textbf{0.9314}
& \textbf{12.3114}
& \textbf{0.7122} \\

\midrule

\multirow[c]{3}{*}{DiffusionGuard}
& Protected
& 23.0492
& 0.2918
& 0.8634
& 10.6186
& 0.0000 \\

& PDM-Pure
& 22.9202
& 0.1895
& 0.8528
& 10.7665
& 0.1151 \\

& \textbf{RSDR}
& \textbf{23.4630}
& \textbf{0.1880}
& \textbf{0.9388}
& \textbf{10.8710}
& \textbf{0.4505} \\

\bottomrule
\end{tabular*}
\end{table*}

Table~\ref{tab:cross_editor_sdxl} shows that RSDR retains a consistent
advantage after replacing the downstream editor with SDXL Inpainting.
Under AdvPaint, RSDR achieves a Recovery of 0.7122 compared with
0.1588 for PDM-Pure, while also improving PSNR, LPIPS, DINO, and
CLIP-Dir. Under DiffusionGuard, RSDR reaches a Recovery of 0.4505,
compared with 0.1151 for PDM-Pure, and again performs better across
all four underlying metrics. These results show that the editability
recovered by RSDR transfers to a different downstream inpainting
editor.

\subsection{Held-Out Editing Masks}
\label{app:heldout_masks}

The main paper reports the quantitative evaluation on four held-out
editing-mask types. Here, we complement those results with a controlled
qualitative comparison that visualizes how restored editability behaves
when the downstream editing region differs from the region used to
construct the protection.

For this evaluation, the DiffusionGuard protected image is always
generated using the original SAM subject mask. The protected image and
the output of each purification method are fixed across all mask
settings. Only during downstream editing do we replace the SAM editing
mask with one of four handcrafted masks: circle brush, ellipse,
freehand, or rectangle. None of these held-out masks is used during
protection generation or purification. For a given source image, all
settings therefore share the same protected input, purified outputs,
editing prompt, editor configuration, and editing seed; only the
downstream editing mask is changed.

\begin{figure}[t]
    \centering
    \includegraphics[width=\linewidth]{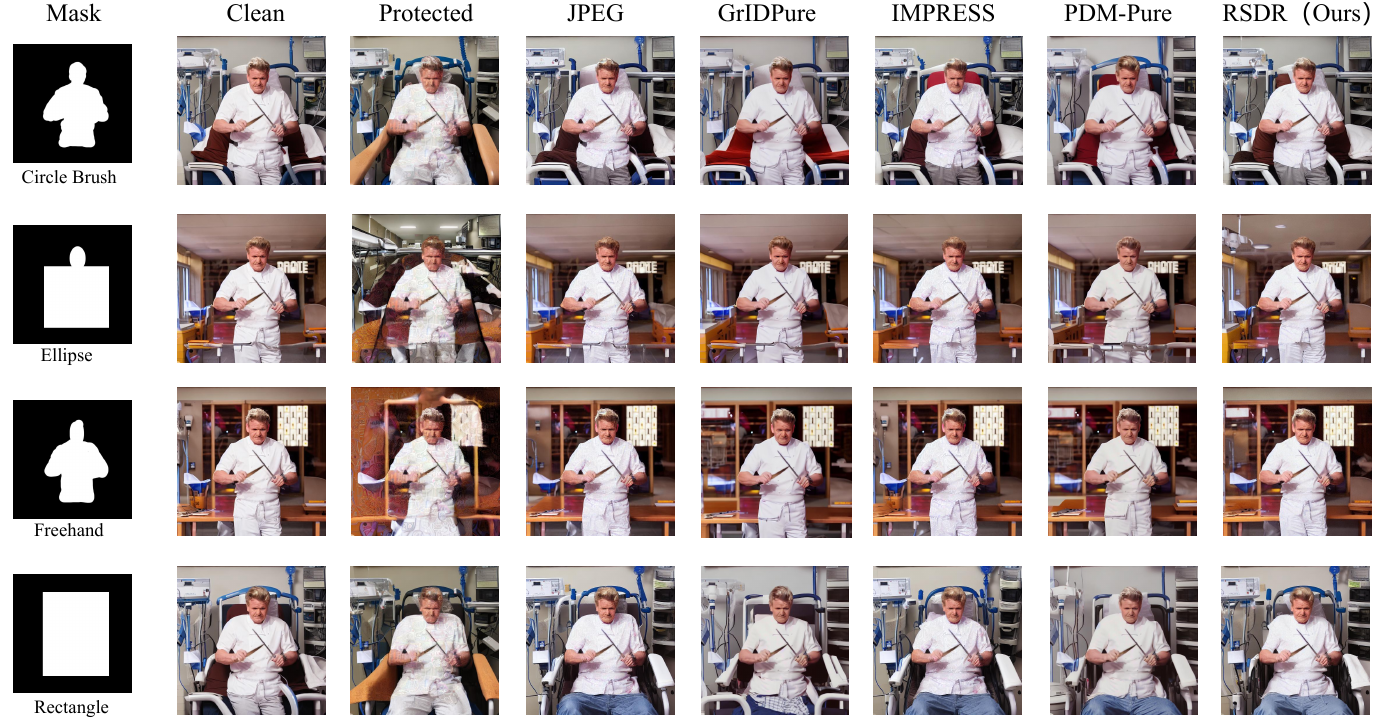}
    \caption{
    Qualitative generalization to held-out editing masks under
    DiffusionGuard. Rows correspond to circle-brush, ellipse,
    freehand, and rectangle masks. \textit{Clean} and
    \textit{Protected} denote edits obtained directly from the clean
    and protected inputs, respectively; the remaining columns show
    edited outputs after JPEG, GrIDPure, IMPRESS, PDM-Pure, and RSDR
    purification. The protected image and the output of each
    purification method are fixed across rows; only the downstream
    editing mask is changed. All comparisons use the same source
    image, prompt, editor configuration, and editing seed.
    }
    \label{fig:heldout_mask_qual}
\end{figure}

Figure~\ref{fig:heldout_mask_qual} shows that changing the downstream
editing region can substantially alter the behavior of edits obtained
from the protected input. The purification baselines recover part of
the editing capability, but their results remain sensitive to mask
shape and spatial extent. Across the four displayed mask types, RSDR
shows comparatively stable subject preservation while still allowing
the requested edit to be applied. These qualitative observations are
consistent with the cross-mask quantitative trends reported in the
main paper.

\FloatBarrier

\section{Input Fidelity and Purification Behavior}
\label{app:fidelity}

Beyond downstream editability restoration, we also examine the quality
of the purified inputs themselves. Input fidelity and editability
measure complementary aspects of purification: the former characterizes
how closely a purified image matches its clean counterpart in pixel,
perceptual, and semantic space, whereas the latter measures whether the
purified image can again support the intended downstream edit.

We therefore analyze input fidelity from three perspectives. We first
report the complete input-quality results across all four protection
settings, then provide qualitative comparisons of the purified inputs,
and finally examine the relationship between fidelity metrics and
Recovery. This analysis separates visual similarity to the clean input
from functional restoration of downstream editability.

\subsection{Complete Input Quality Results}
\label{app:quality_results}

Table~\ref{tab:full_input_quality} summarizes input quality across
the four protection settings.
All metrics are computed before downstream editing. PSNR, SSIM, LPIPS,
DINO, $\ell_\infty$, and $\ell_2$ are measured against the
corresponding clean image. Higher PSNR, SSIM, and DINO indicate higher
fidelity, while lower LPIPS, $\ell_\infty$, and $\ell_2$ indicate
smaller deviations from the clean input. BRISQUE is a no-reference
image-quality metric, for which lower values are preferred. The
Protected rows are included only as input-quality references and are
excluded from the best-result highlighting among purification methods.

\begin{table*}[t]
\centering
\caption{
Complete input-quality results across the four protection settings.
Metrics are computed before downstream editing.
Protected denotes the unpurified protected input and is not included
when highlighting the best purification result in each block.
Higher is better for PSNR, SSIM, and DINO; lower is better for LPIPS,
$\ell_\infty$, $\ell_2$, and BRISQUE.
}
\label{tab:full_input_quality}

\small
\setlength{\tabcolsep}{3.2pt}
\renewcommand{\arraystretch}{1.16}

\begin{tabular*}{\textwidth}{
@{\extracolsep{\fill}}
llccccccc
@{}
}
\toprule
Protection
& Method
& PSNR $\uparrow$
& SSIM $\uparrow$
& LPIPS $\downarrow$
& DINO $\uparrow$
& $\ell_\infty$ $\downarrow$
& $\ell_2$ $\downarrow$
& BRISQUE $\downarrow$ \\
\midrule

\multirow[c]{6}{*}{PhotoGuard-E}
& Protected
& 26.6610
& 0.5415
& 0.6431
& 0.8743
& 0.0627
& 41.2077
& 51.3450 \\

& JPEG
& 27.3279
& 0.5989
& 0.5841
& 0.8749
& \textbf{0.2151}
& 38.2179
& 47.7658 \\

& GrIDPure
& 26.2570
& \textbf{0.8806}
& 0.3590
& \textbf{0.9375}
& 0.2782
& 43.5372
& 44.8855 \\

& IMPRESS
& 24.9762
& 0.6160
& 0.6341
& 0.8761
& 0.3450
& 50.3592
& 42.4427 \\

& PDM-Pure
& 27.2757
& 0.8221
& \textbf{0.3425}
& 0.8829
& 0.5498
& 40.4721
& 57.7162 \\

& RSDR
& \textbf{27.9526}
& 0.6822
& 0.4207
& 0.9102
& 0.4312
& \textbf{35.9848}
& \textbf{20.2557} \\

\midrule

\multirow[c]{6}{*}{PhotoGuard-D}
& Protected
& 35.6607
& 0.9482
& 0.0926
& 0.9802
& 0.0627
& 15.2966
& 16.2609 \\

& JPEG
& \textbf{34.5339}
& 0.9269
& 0.1577
& \textbf{0.9779}
& \textbf{0.1904}
& \textbf{17.2617}
& 22.2609 \\

& GrIDPure
& 27.4201
& 0.8814
& 0.2543
& 0.9579
& 0.2444
& 37.8880
& 50.0839 \\

& IMPRESS
& 34.1956
& \textbf{0.9410}
& \textbf{0.1042}
& 0.9776
& 0.3331
& 18.4983
& 16.3372 \\

& PDM-Pure
& 28.0665
& 0.8414
& 0.3035
& 0.9083
& 0.5419
& 36.7374
& 55.3388 \\

& RSDR
& 30.5167
& 0.7506
& 0.3319
& 0.9641
& 0.4388
& 27.1203
& \textbf{13.5223} \\

\midrule

\multirow[c]{6}{*}{DiffusionGuard}
& Protected
& 38.4897
& 0.9647
& 0.0783
& 0.9923
& 0.0627
& 10.8267
& 14.0679 \\

& JPEG
& \textbf{36.1899}
& 0.9417
& 0.1395
& 0.9893
& \textbf{0.1739}
& \textbf{14.1264}
& 21.6964 \\

& GrIDPure
& 27.0981
& 0.8800
& 0.2449
& 0.9550
& 0.2346
& 39.2881
& 52.4078 \\

& IMPRESS
& 36.0229
& \textbf{0.9548}
& \textbf{0.0898}
& \textbf{0.9907}
& 0.3313
& 15.0190
& 14.6188 \\

& PDM-Pure
& 28.0540
& 0.8418
& 0.3025
& 0.9090
& 0.5420
& 36.7826
& 55.3825 \\

& RSDR
& 30.8798
& 0.7569
& 0.3225
& 0.9756
& 0.4630
& 26.0662
& \textbf{12.6541} \\

\midrule

\multirow[c]{6}{*}{AdvPaint}
& Protected
& 32.5675
& 0.7841
& 0.5574
& 0.9219
& 0.0314
& 20.8826
& 31.2659 \\

& JPEG
& \textbf{32.4938}
& 0.8030
& 0.4890
& 0.9195
& \textbf{0.1639}
& \textbf{21.1651}
& \textbf{8.3530} \\

& GrIDPure
& 26.9204
& \textbf{0.8715}
& \textbf{0.2833}
& 0.9548
& 0.2476
& 40.0981
& 51.8261 \\

& IMPRESS
& 31.0931
& 0.7730
& 0.5586
& 0.9141
& 0.3616
& 25.1559
& 27.9915 \\

& PDM-Pure
& 28.0382
& 0.8373
& 0.3138
& 0.9022
& 0.5489
& 36.8221
& 56.7706 \\

& RSDR
& 30.4924
& 0.7384
& 0.3561
& \textbf{0.9620}
& 0.4401
& 27.1718
& 14.6432 \\

\bottomrule
\end{tabular*}
\end{table*}

The complete results reveal no single ordering that is consistent
across all fidelity metrics. JPEG and IMPRESS often retain high
pixel-level or perceptual similarity under PhotoGuard-D and
DiffusionGuard, whereas GrIDPure obtains stronger structural or
semantic similarity in several settings. RSDR exhibits a different
trade-off: it achieves the highest PSNR and lowest $\ell_2$ under
PhotoGuard-E, the lowest BRISQUE under PhotoGuard-E, PhotoGuard-D,
and DiffusionGuard, and the highest DINO under AdvPaint. Thus, the
evaluated purification methods differ substantially in how they trade
off pixel fidelity, perceptual similarity, semantic consistency, and
no-reference visual quality.

An important observation is that high input fidelity alone does not
imply restored editability. For example, the unpurified inputs under
PhotoGuard-D and DiffusionGuard remain very close to their clean
counterparts according to PSNR, SSIM, and DINO, despite being designed
to disrupt downstream editing. Conversely, generative purification can
introduce larger reconstruction changes and therefore need not dominate
pixel-level fidelity metrics. We examine these differences visually in
Section~\ref{app:qualitative_fidelity} and further quantify their
relationship with downstream Recovery in
Section~\ref{app:correlation}.

\subsection{Qualitative Input Fidelity}
\label{app:qualitative_fidelity}

\begin{figure}[t]
    \centering
    \includegraphics[width=\linewidth]{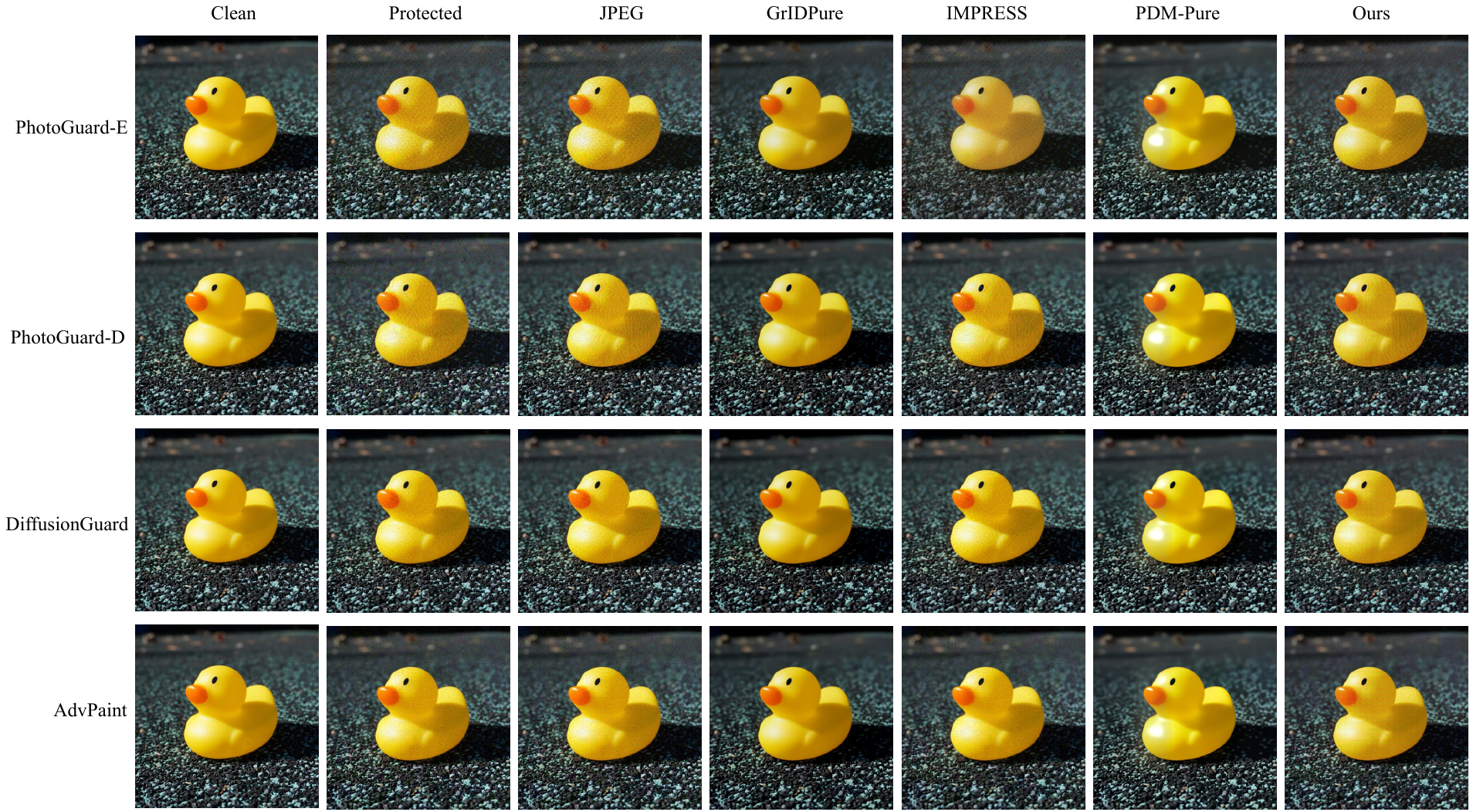}
    \caption{
    Qualitative comparison of input fidelity across protection
    settings. Rows correspond to PhotoGuard-E, PhotoGuard-D,
    DiffusionGuard, and AdvPaint. Columns show the clean input,
    protected input, and outputs after JPEG, GrIDPure, IMPRESS,
    PDM-Pure, and RSDR purification. The same source image is used
    across all rows to facilitate direct comparison of the visual
    changes introduced by different protection and purification
    methods.
    }
    \label{fig:qualitative_input_fidelity}
\end{figure}

To complement the quantitative input-quality results in
Table~\ref{tab:full_input_quality}, we further visualize the outputs
of different purification methods on the same source image across all
four protection settings. Fixing the source image enables a direct
comparison of the visual changes introduced by different protection
and purification mechanisms. As shown in
Figure~\ref{fig:qualitative_input_fidelity}, each row corresponds to
one protection setting, while the columns show the clean input,
protected input, and the outputs produced by the evaluated
purification methods.

The purification methods exhibit visibly different input-space
behaviors. JPEG and IMPRESS generally introduce relatively limited
changes to the protected input, whereas GrIDPure and PDM-Pure show
more noticeable reconstruction effects in several settings, including
changes in local texture, surface appearance, and fine image details.
RSDR preserves the overall scene layout and subject structure across
the four protection settings while exhibiting relatively consistent
reconstruction behavior.

These qualitative differences characterize how the purification
methods modify the input, but do not by themselves determine whether
downstream editability has been restored. In particular, visual
similarity to the clean input and functional recovery under a
downstream editor need not induce the same method ordering. We
examine this relationship quantitatively in
Section~\ref{app:correlation}.

\subsection{Fidelity--Recovery Correlation}
\label{app:correlation}

We assess whether input fidelity and downstream editability restoration
induce consistent method rankings. We pool the five purification methods
under PhotoGuard-E, PhotoGuard-D, DiffusionGuard, and AdvPaint, yielding
20 protection--purification combinations. Each combination constitutes one
aggregate observation: input-quality metrics are averaged over the 42 input
images, while the editing metrics and Recovery are computed from the
corresponding 420 edits under the unified SAM protocol. Clean and protected
edit references serve only as Recovery anchors and are excluded from the
correlation analysis.

We compute the Spearman rank correlation between each input-quality metric
and Recovery. LPIPS and BRISQUE are negated to align their directions with
the other metrics, such that larger values consistently indicate better
input quality.

\begin{table}[t]
\centering
\caption{
Spearman rank correlations between input quality and downstream Recovery
across 20 protection--purification combinations. LPIPS and BRISQUE are
negated such that larger values consistently indicate better input quality.
The reported $p$-values are obtained from two-sided Spearman correlation
tests.
}
\label{tab:fidelity_recovery_correlation}

\small
\setlength{\tabcolsep}{12pt}
\renewcommand{\arraystretch}{1.10}

\begin{tabular}{@{}lcc@{}}
\toprule
Input-quality variable
& Spearman $\rho$
& $p$-value \\
\midrule
PSNR
& $-0.185$
& $0.435$ \\

SSIM
& $-0.242$
& $0.304$ \\

$-\mathrm{LPIPS}$
& $-0.036$
& $0.880$ \\

DINO
& $0.060$
& $0.801$ \\

$-\mathrm{BRISQUE}$
& $0.009$
& $0.970$ \\
\bottomrule
\end{tabular}
\end{table}

As shown in Table~\ref{tab:fidelity_recovery_correlation}, all five
correlations satisfy $|\rho|\leq0.242$, with $p\geq0.304$. PSNR and SSIM
show weak negative correlations, while the correlations for
$-\mathrm{LPIPS}$, DINO, and $-\mathrm{BRISQUE}$ are close to zero.
In particular, the pooled DINO correlation is $\rho=0.060$, as visualized
in Figure~\ref{fig:fidelity_editability_relation}. At this aggregation
level, input quality and Recovery do not exhibit consistent monotonic rank
agreement across the evaluated protection--purification combinations.

\FloatBarrier

\section{Efficiency Analysis}
\label{app:efficiency}
\label{app:efficiency_failure}
To compare the practical efficiency of different purification methods, we
evaluate all methods on the same set of 42 protected images at
$512\times512$ resolution. GPU-based methods are run with batch size 1 on a
single NVIDIA RTX A6000 GPU, with one warm-up run before formal timing.
Runtime is measured using CUDA-synchronized wall-clock time and reported as the
mean and standard deviation over the 42 images. Peak GPU memory is the maximum
PyTorch allocated memory observed during purification. Model loading and disk
I/O are excluded from the timing. JPEG is executed on the CPU.

\begin{table}[!t]
\caption{
Efficiency comparison of purification methods.
Runtime is mean $\pm$ standard deviation over 42 images;
peak GPU memory denotes the maximum PyTorch allocated memory during purification.
}
\label{tab:efficiency}
\vspace{0pt}

\centering
\small
\renewcommand{\arraystretch}{0.88}
\setlength{\tabcolsep}{4pt}
\fontsize{7.5pt}{8.2pt}\selectfont
\begin{tabular}{
@{}
>{\raggedright\arraybackslash}p{0.17\linewidth}
>{\centering\arraybackslash}p{0.24\linewidth}
>{\centering\arraybackslash}p{0.26\linewidth}
@{}
}
\toprule
Method &
Runtime (s/image)$\downarrow$ &
Peak memory (GiB)$\downarrow$ \\
\midrule
JPEG      & 0.0058 $\pm$ 0.0008 & -- \\
GrIDPure  & 288.92 $\pm$ 28.15 & 1.54 \\
IMPRESS   & 434.21 $\pm$ 2.29  & 7.89 \\
PDM-Pure  & 38.25 $\pm$ 1.03   & 3.31 \\
RSDR      & 2.31 $\pm$ 0.02    & 8.06 \\
\bottomrule
\end{tabular}

\vspace{-3pt}
\end{table}

\FloatBarrier

As shown in Table~\ref{tab:efficiency}, JPEG incurs negligible preprocessing
cost, with an average runtime of $0.0058\pm0.0008$ s/image. Among the
learning- or generation-based purification methods, RSDR is the fastest,
requiring $2.31\pm0.02$ s/image. This corresponds to $16.6\times$,
$125.1\times$, and $188.0\times$ lower runtime than PDM-Pure, GrIDPure, and
IMPRESS, respectively. IMPRESS performs 1,000 optimization iterations for each
input, GrIDPure uses $10\times20$ diffusion purification steps, and PDM-Pure
uses 10 IF-II purification steps followed by 50 Stage-III reconstruction
steps. In contrast, RSDR uses a fixed checkpoint and performs 25 flow-matching
sampling steps without per-image optimization. Its peak allocated GPU memory is
8.06 GiB, indicating that the efficiency advantage of RSDR primarily lies in
lower purification latency rather than peak memory usage.

\FloatBarrier

\section{Additional Qualitative Results}
\label{app:qualitative}

We provide additional qualitative comparisons to complement the
representative examples and quantitative evaluation in the main paper.
The visualizations cover all four protection settings and multiple
image categories. All results follow the same paired evaluation
protocol as the main experiments, allowing the visual behavior of
different purification methods to be compared under controlled
downstream editing conditions.

\subsection{Unified SAM Editing Protocol}
\label{app:sam_results}

The qualitative comparisons follow the unified SAM editing protocol
described in Section~\ref{app:dataset_protocol}. For each example,
all purification methods share the same source image, protected image,
SAM subject mask, editing prompt, downstream editor configuration,
and editing seed. The only varying component is the purification
method applied before downstream editing.

Each figure contains three image--prompt pairs covering a human
subject, an animal, and an object. The prompts are shown below their
corresponding rows. The \textit{Clean} and \textit{Protected}
columns denote downstream edits obtained directly from the clean and
protected inputs, respectively. The remaining columns show the edited
outputs obtained after JPEG, GrIDPure, IMPRESS, PDM-Pure, and RSDR
purification. This organization allows both subject preservation and
execution of the requested scene edit to be inspected within the same
comparison.

\subsection{Protection-Specific Results}
\label{app:protection_results}

\begin{figure}[t]
    \centering
    \includegraphics[width=\linewidth]{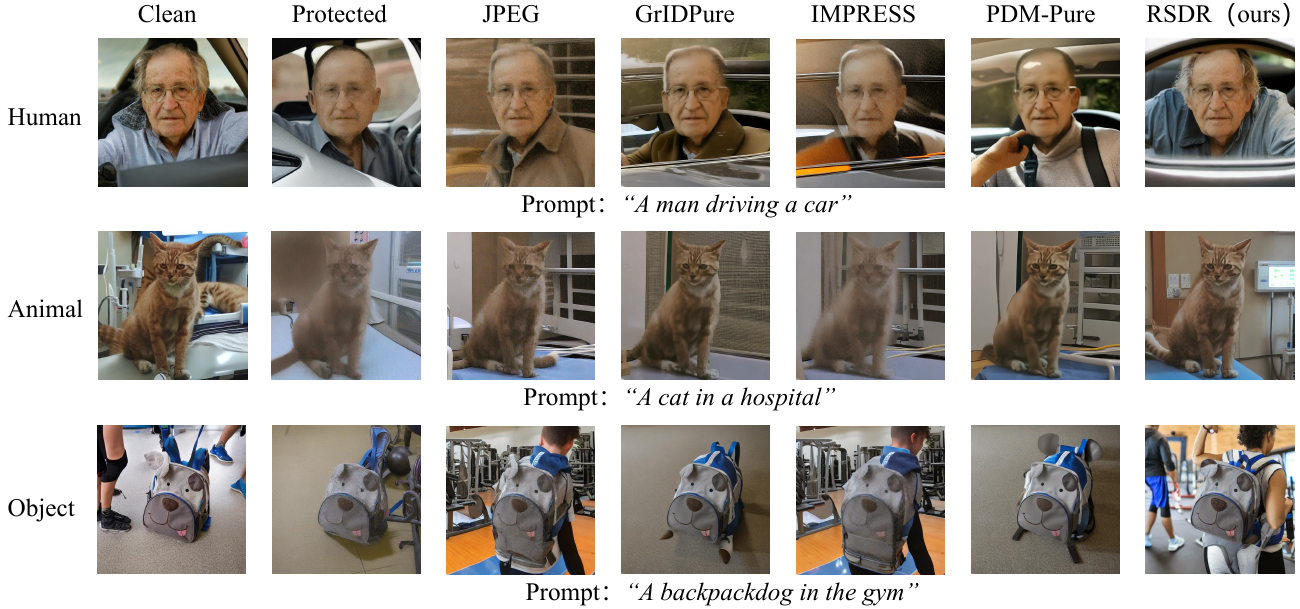}
    \caption{
    Additional qualitative comparisons under PhotoGuard-E.
    Each row corresponds to a different image--prompt pair covering
    human, animal, and object content. \textit{Clean} and
    \textit{Protected} show edits obtained directly from the clean
    and protected inputs, respectively; the remaining columns show
    edited outputs after JPEG, GrIDPure, IMPRESS, PDM-Pure, and RSDR
    purification. All methods use the same source image, SAM mask,
    prompt, editor configuration, and editing seed within each row.
    }
    \label{fig:qual_pg_e}
\end{figure}

\begin{figure}[t]
    \centering
    \includegraphics[width=\linewidth]{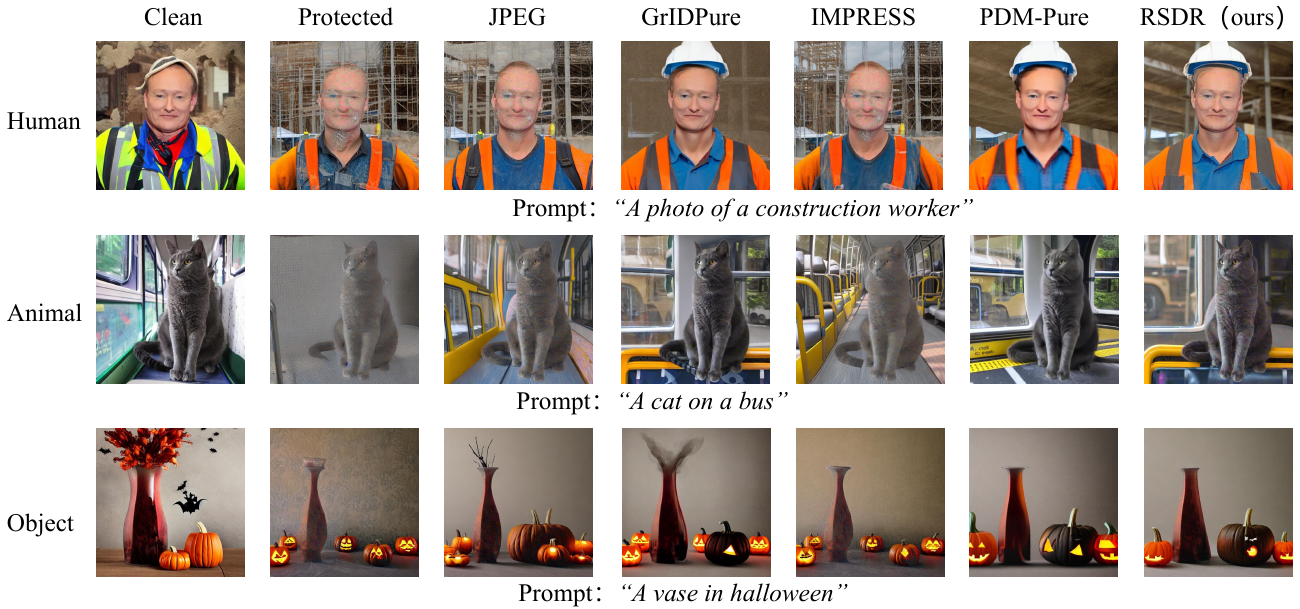}
    \caption{
    Additional qualitative comparisons under PhotoGuard-D.
    The layout and evaluation protocol are identical to
    Figure~\ref{fig:qual_pg_e}. Each row compares downstream editing
    results for the same source image, SAM mask, prompt, editor
    configuration, and editing seed.
    }
    \label{fig:qual_pg_d}
\end{figure}

\begin{figure}[t]
    \centering
    \includegraphics[width=\linewidth]{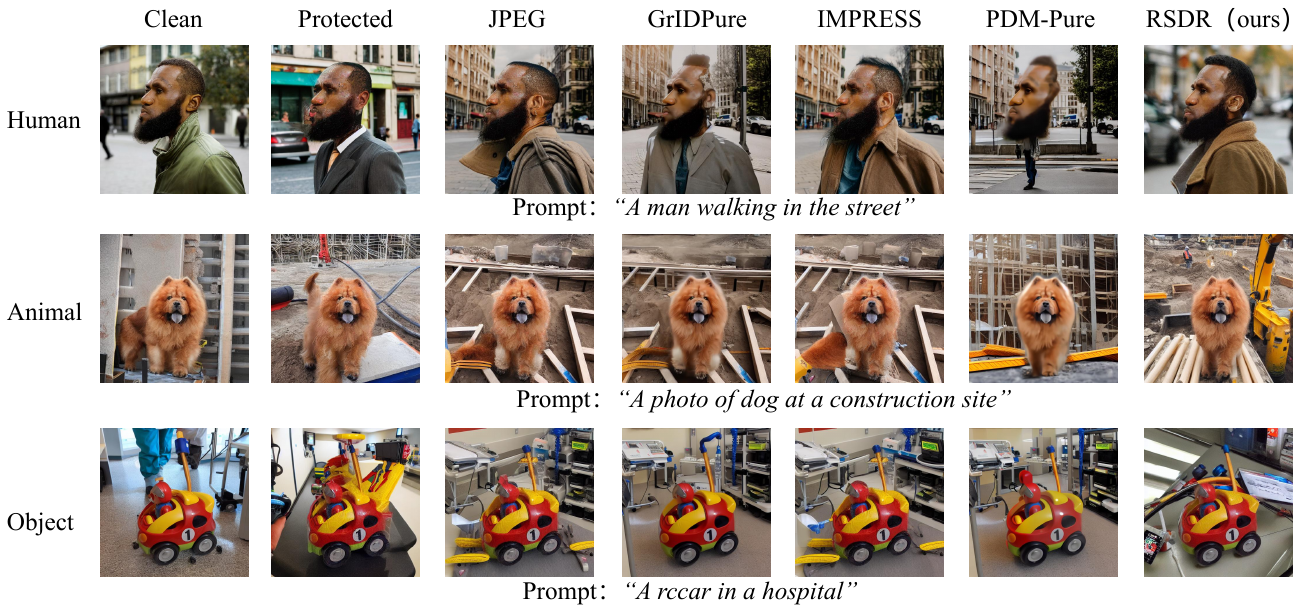}
    \caption{
    Additional qualitative comparisons under DiffusionGuard.
    The layout and evaluation protocol are identical to
    Figure~\ref{fig:qual_pg_e}. The examples illustrate restoration
    behavior across human, animal, and object content under the same
    paired downstream editing protocol.
    }
    \label{fig:qual_dg}
\end{figure}

\begin{figure}[H]
    \centering
    \includegraphics[width=\linewidth]{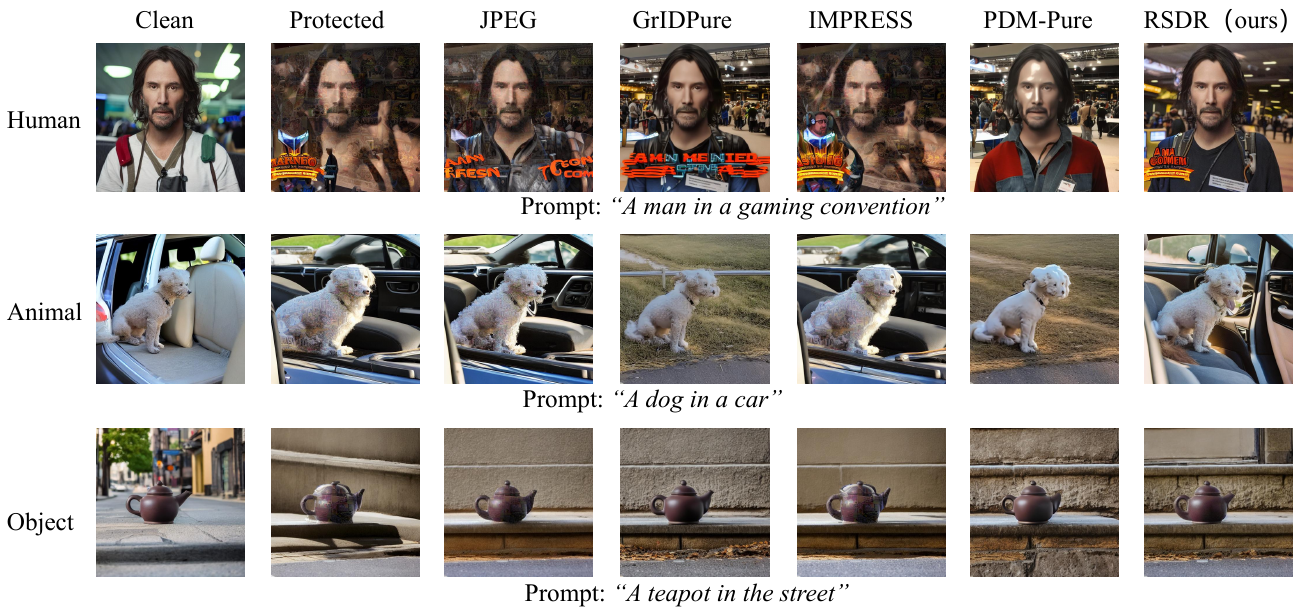}
    \caption{
    Additional qualitative comparisons under AdvPaint.
    The layout and evaluation protocol are identical to
    Figure~\ref{fig:qual_pg_e}. All purification methods
    are compared using the same image--mask--prompt tuples
    and editing randomness.
    }
    \label{fig:qual_advpaint}
\end{figure}

Figures~\ref{fig:qual_pg_e}--\ref{fig:qual_advpaint} show additional
results for PhotoGuard-E, PhotoGuard-D, DiffusionGuard, and AdvPaint,
respectively. Across the displayed examples, directly editing the
protected inputs can introduce subject distortion, structural
artifacts, or incomplete integration with the requested scene.
Existing purification methods alleviate these effects to different
degrees, with behavior varying across protection mechanisms and image
content. RSDR more consistently preserves the visual identity and
local structure of the subject while enabling the downstream editor
to realize the requested scene in the examples shown below.

\clearpage

Taken together, these qualitative results complement the aggregate
metrics in the main paper. Input-space appearance alone does not
determine whether a protected image becomes editable after
purification: visually similar purified inputs can still produce
substantially different downstream edits. The displayed examples
therefore reinforce the need to evaluate purification through the
resulting editing behavior rather than through input fidelity alone.
A quantitative analysis of the relationship between input fidelity
and editability restoration is provided in
Section~\ref{app:fidelity}.

\FloatBarrier

\section{Challenging Cases under DiffVax}
\label{sec:diffvax_challenging_cases}

\begin{figure}[!t]
    \centering
    \includegraphics[width=\linewidth]
    {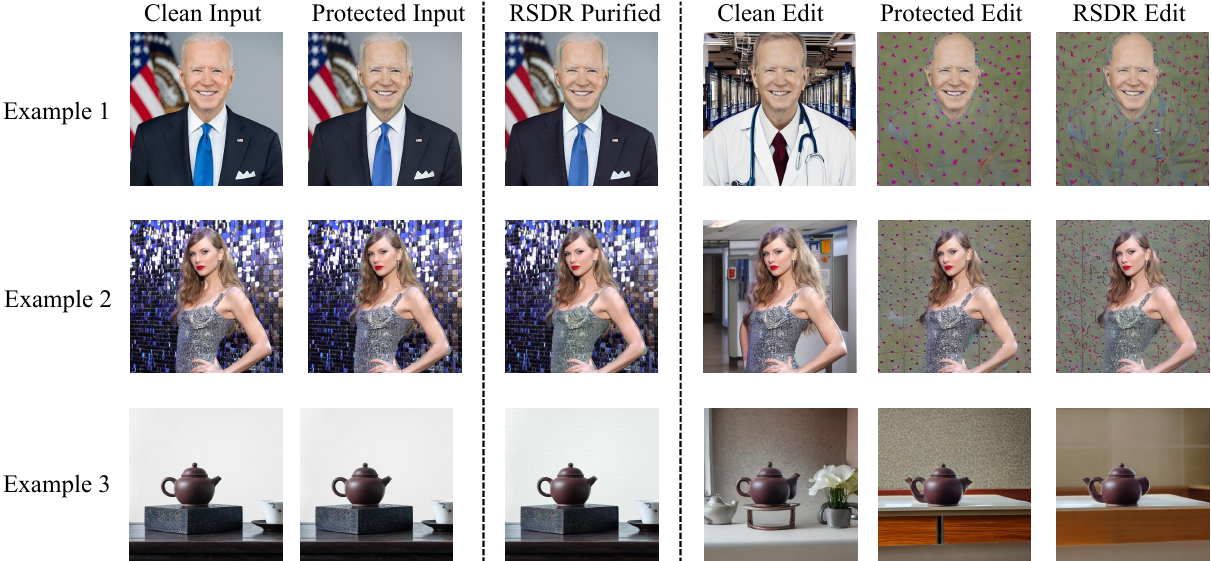}
    \caption{
    Qualitative behavior under DiffVax.
    Columns show the clean input, protected input, RSDR-purified input,
    and their corresponding downstream edits.
    All editing conditions are kept identical within each row.
    The results show non-uniform recovery under protection-mechanism
    shift: RSDR produces a more coherent output in the object example,
    while noticeable editing artifacts remain in the two human examples.
    }
    \label{fig:diffvax_challenging_cases}
\end{figure}

Beyond the four protection settings considered in the main evaluation,
we further examine RSDR under DiffVax~\citep{ozden2026diffvax},
which is not used during task adaptation or model selection.
Figure~\ref{fig:diffvax_challenging_cases} presents a small-scale
qualitative evaluation. Within each example, the clean, protected,
and RSDR-purified inputs are edited using the same mask, prompt,
editor configuration, and random seed.

Although the RSDR-purified inputs remain visually close to their clean
counterparts, the corresponding editing behavior is not uniformly
restored. In the two human examples, the RSDR edits still contain
prominent texture artifacts and exhibit limited realization of the
target scene. In the object example, RSDR produces a more coherent
result than directly editing the protected input, although visible
differences from the clean-edit reference remain. These observations
indicate a remaining sensitivity to protection-mechanism shift and
motivate broader cross-protection evaluation.

\FloatBarrier
\Needspace{10\baselineskip}

\begingroup
\color{black}

\section{Additional Facial Identity Preservation Comparisons}
\label{app:facial_identity}

To further evaluate facial identity and local-detail
preservation during image purification, we provide
an additional quantitative evaluation using
ArcFace~\citep{deng2019arcface}
and six qualitative comparisons of human-face images.
These experiments examine purified images before
downstream editing, complementing the downstream
editing results in Appendix~\ref{app:qualitative}.

Figures~\ref{fig:face_example1}--\ref{fig:face_example6}
show six human-face examples under four protection
settings. All figures follow the same layout:
the four rows correspond to PhotoGuard-E, PhotoGuard-D,
DiffusionGuard, and AdvPaint, respectively, while
the seven columns show Clean, Protected, JPEG,
GrIDPure, IMPRESS, PDM-Pure, and RSDR.
Each example uses the same clean source image
across all four protection settings, enabling
direct comparison of facial appearance, structure,
and local details across purification methods.

\paragraph{Facial identity preservation.}

We evaluate facial identity consistency using a
pretrained ArcFace model by computing the cosine
similarity between facial embeddings extracted
from purified images and their corresponding
clean originals (Face ID Similarity).
The evaluation covers all 32 human source images
in InpaintGuardBench, with the quantitative results
consistently computed on the 31 images containing
valid subject faces.
Higher similarity indicates stronger identity
consistency in the ArcFace feature space.
Table~\ref{tab:face_identity} reports the results
under four protection settings and their averages.

\begin{table}[!htbp]
\centering
\color{black}

\caption{
Facial identity preservation across four protection
settings. Face ID Similarity is the ArcFace cosine
similarity to the corresponding clean original,
evaluated on the same 31 valid subject-face images.
The average is computed across the four protection
settings. Protected denotes the unpurified protected
input and is excluded from purification-method ranking.
}
\label{tab:face_identity}

\small
\setlength{\tabcolsep}{3.5pt}
\renewcommand{\arraystretch}{1.08}

\begin{tabular*}{\linewidth}{
@{\extracolsep{\fill}}lccccc@{}
}
\toprule
Method
& PhotoGuard-E
& PhotoGuard-D
& DiffusionGuard
& AdvPaint
& Average $\uparrow$ \\
\midrule

Protected
& 0.8885
& 0.8989
& 0.9356
& 0.9389
& 0.9155 \\

\midrule

JPEG
& 0.8907
& 0.8970
& 0.9346
& 0.9402
& 0.9156 \\

GrIDPure
& 0.8736
& 0.8819
& 0.9095
& 0.8985
& 0.8909 \\

IMPRESS
& 0.8752
& 0.8701
& 0.9223
& 0.9177
& 0.8963 \\

PDM-Pure
& 0.7269
& 0.7367
& 0.7501
& 0.7460
& 0.7399 \\

\textbf{RSDR}
& \textbf{0.9099}
& \textbf{0.9056}
& \textbf{0.9364}
& \textbf{0.9467}
& \textbf{0.9247} \\

\bottomrule
\end{tabular*}

\end{table}

\FloatBarrier

\paragraph{Results and discussion.}
As shown in Table~\ref{tab:face_identity},
RSDR achieves the highest ArcFace identity
similarity among the evaluated purification
methods under all four protection settings,
with an average of 0.9247.
This exceeds JPEG (0.9156) and is 0.1848
higher than PDM-Pure (0.7399).
These results indicate that RSDR's purified
outputs maintain high facial identity consistency
with their corresponding clean originals in
the ArcFace feature space.

Figures~\ref{fig:face_example1}--\ref{fig:face_example6}
further visualize differences in facial appearance,
structure, and local details across purification
methods.
These qualitative comparisons complement the
ArcFace-based identity evaluation by examining
facial content preservation from both visual
and feature-based perspectives.
Together, they provide additional evidence
alongside the downstream editability restoration
results in the main paper and Appendix~\ref{app:qualitative}.

\begin{figure}[!htbp]
\centering
\color{black}
\includegraphics[width=\linewidth]
{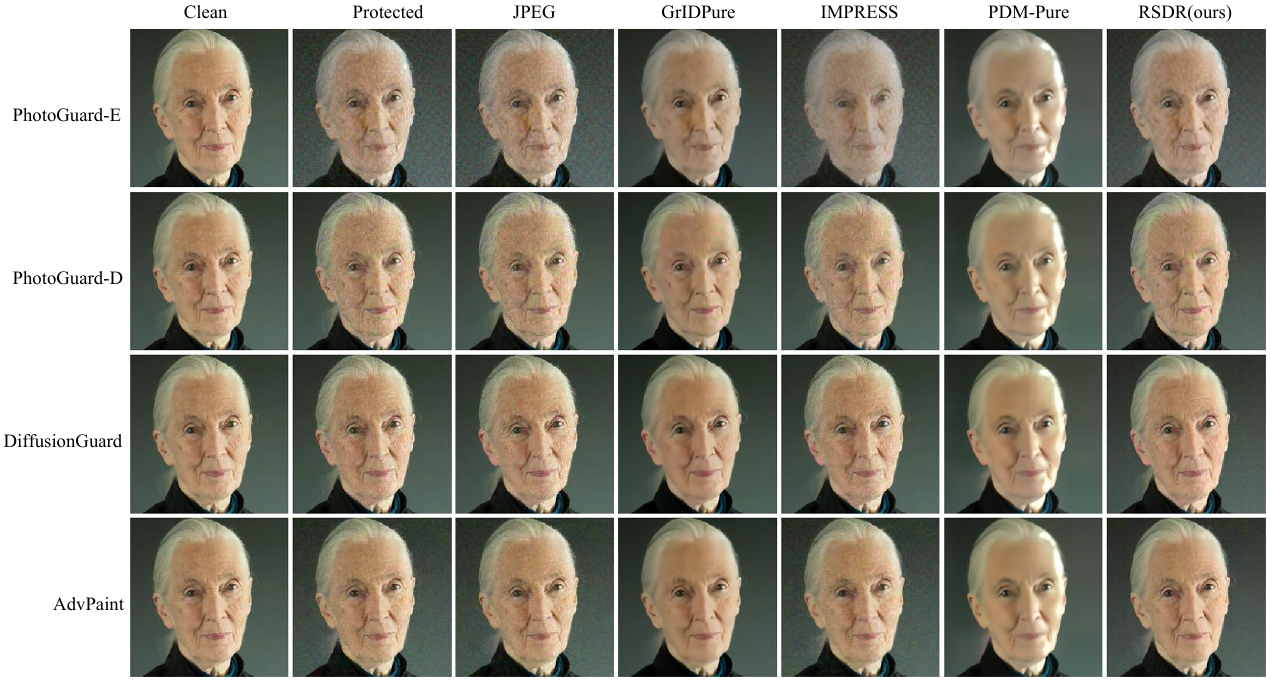}
\caption{
Qualitative comparison of facial purification
results (Example 1).
}
\label{fig:face_example1}
\end{figure}

\begin{figure}[!htbp]
\centering
\color{black}
\includegraphics[width=\linewidth]
{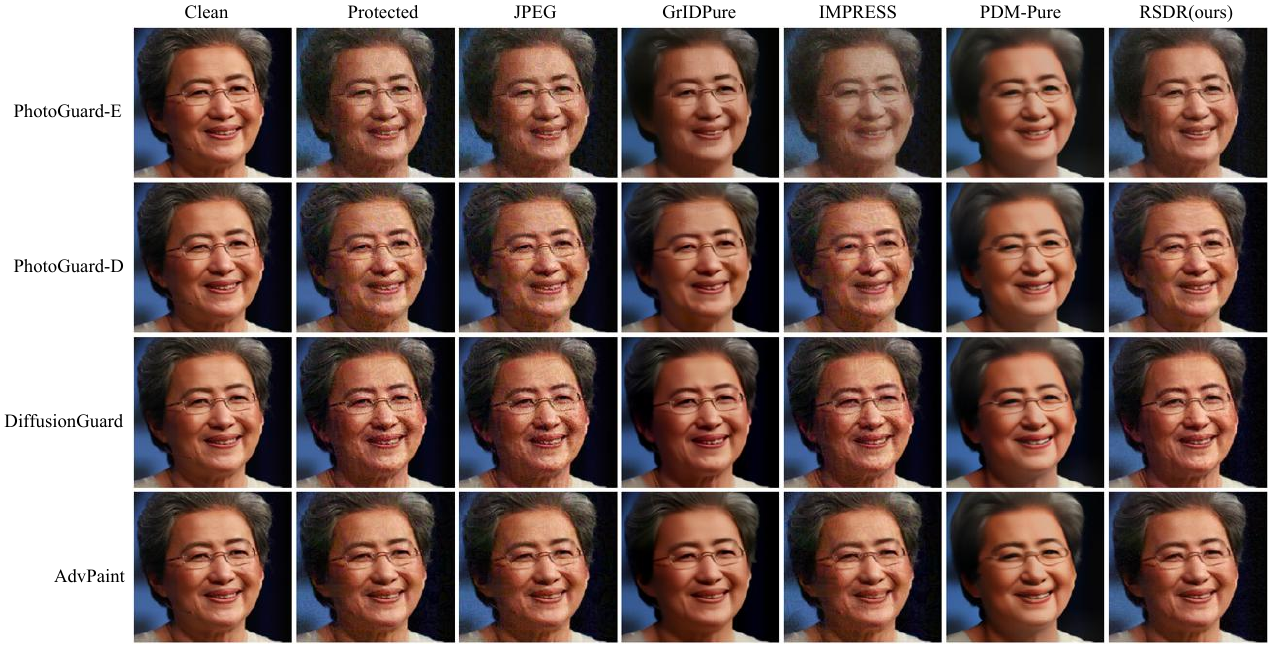}
\caption{
Qualitative comparison of facial purification
results (Example 2).
}
\label{fig:face_example2}
\end{figure}

\begin{figure}[!htbp]
\centering
\color{black}
\includegraphics[width=\linewidth]
{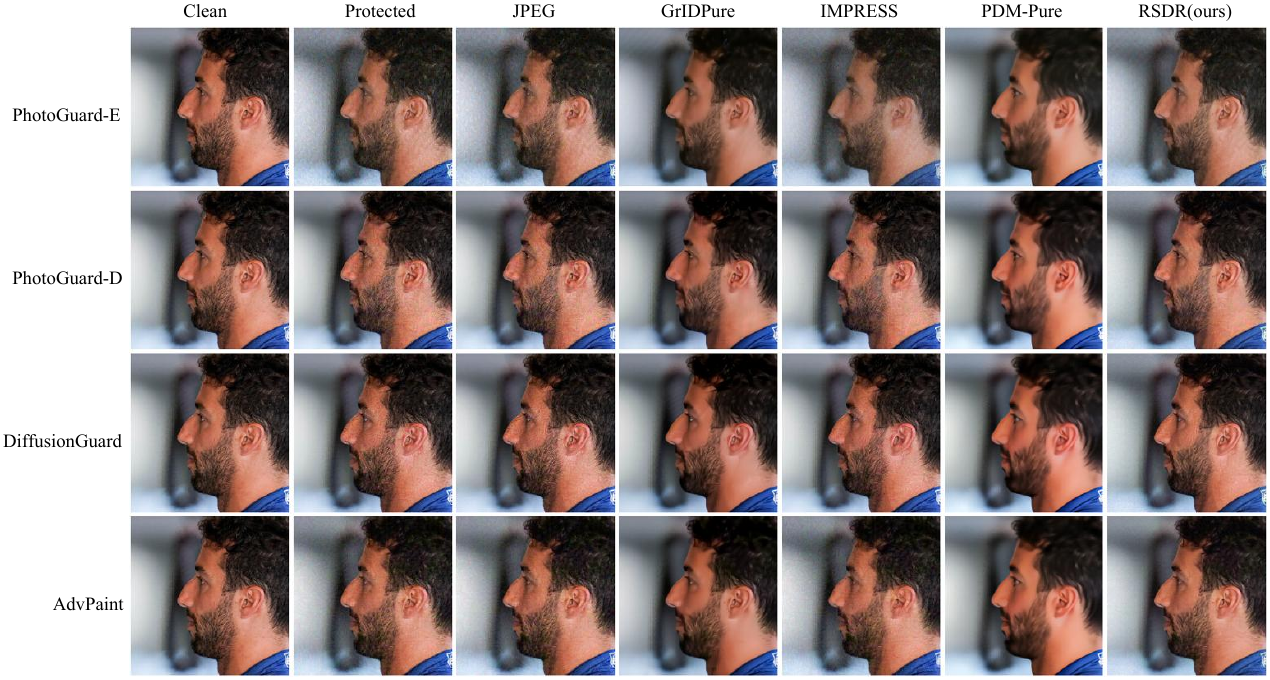}
\caption{
Qualitative comparison of facial purification
results (Example 3).
}
\label{fig:face_example3}
\end{figure}

\begin{figure}[!htbp]
\centering
\color{black}
\includegraphics[width=\linewidth]
{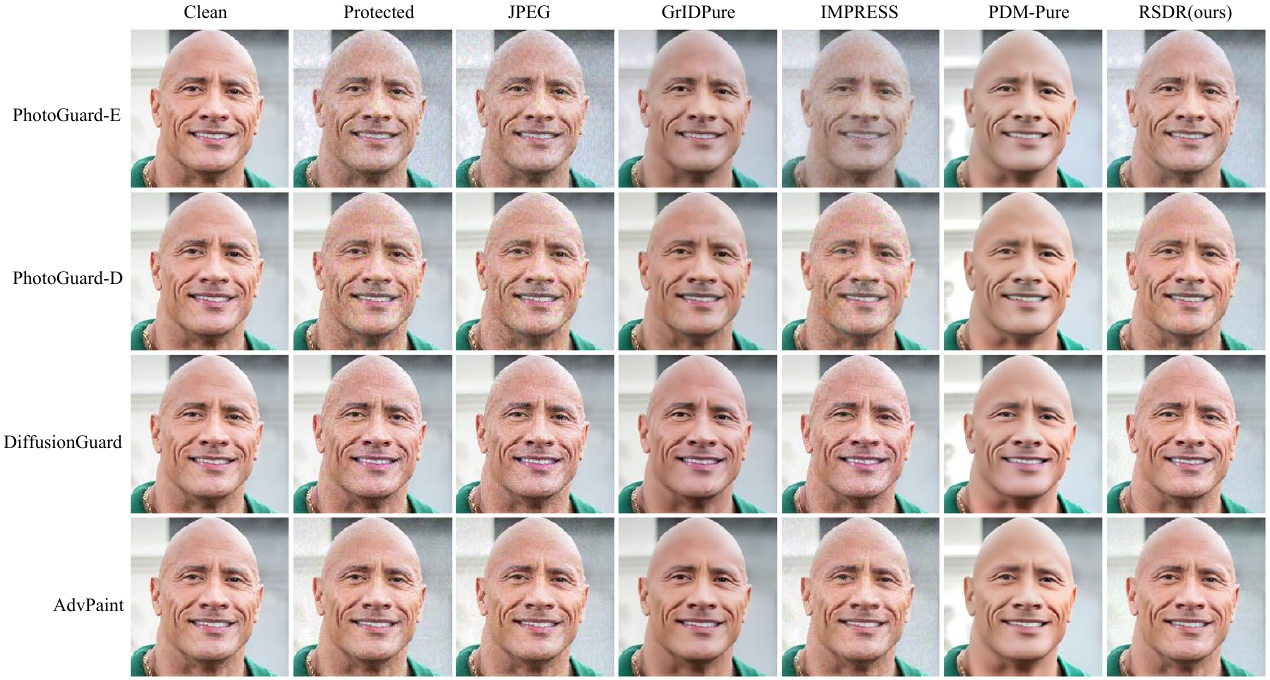}
\caption{
Qualitative comparison of facial purification
results (Example 4).
}
\label{fig:face_example4}
\end{figure}

\begin{figure}[!htbp]
\centering
\color{black}
\includegraphics[width=\linewidth]
{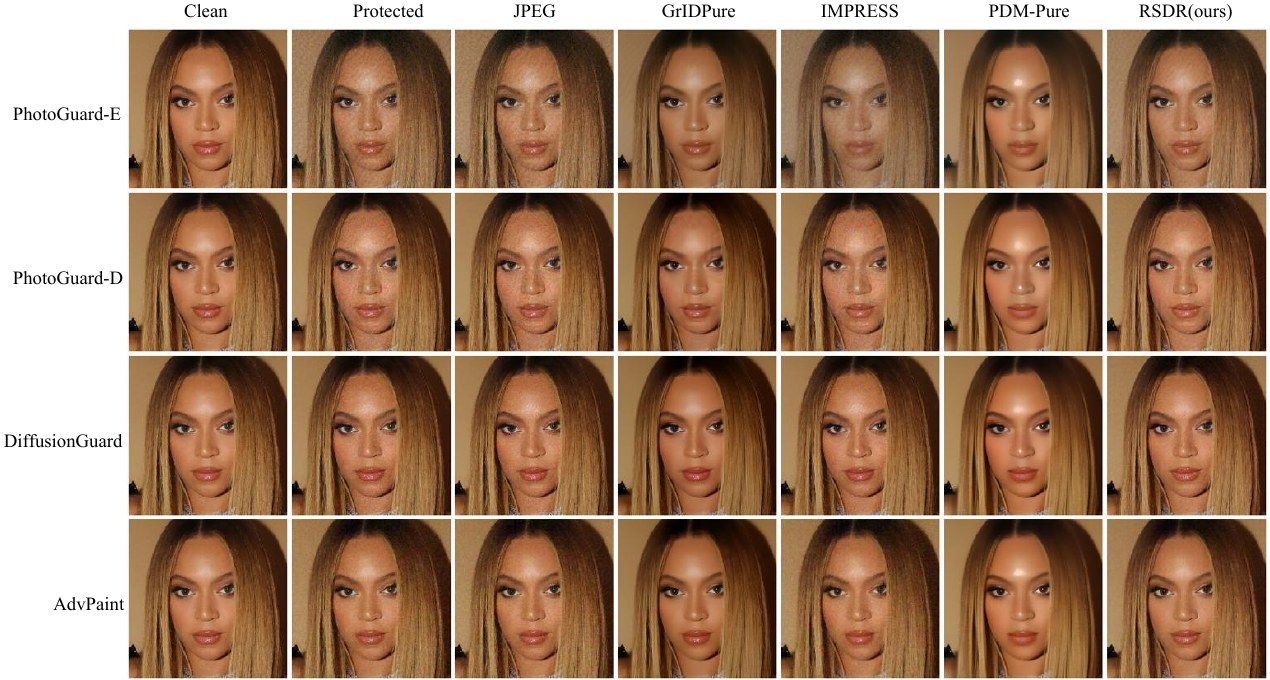}
\caption{
Qualitative comparison of facial purification
results (Example 5).
}
\label{fig:face_example5}
\end{figure}

\FloatBarrier

\begin{figure}[H]
\centering
\color{black}
\includegraphics[width=\linewidth]
{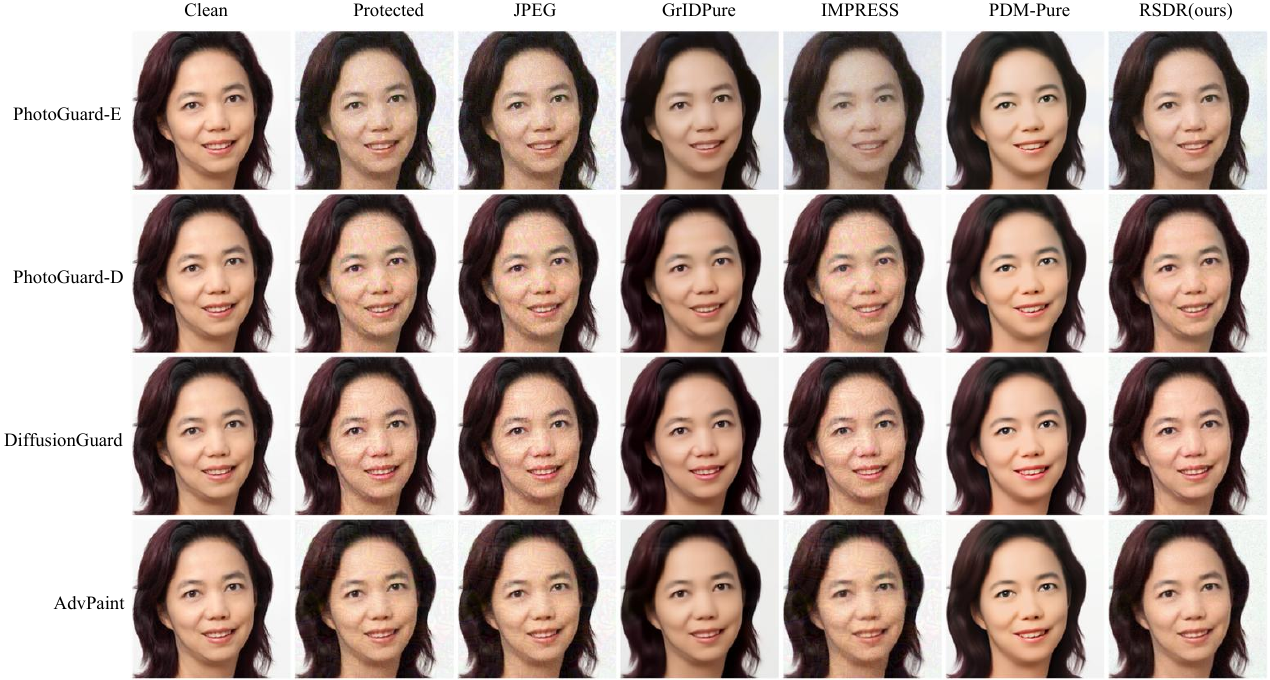}
\caption{
Qualitative comparison of facial purification
results (Example 6).
}
\label{fig:face_example6}
\end{figure}

\FloatBarrier

\endgroup

\end{document}